\pdfoutput=1
\documentclass[letterpaper]{article} 
\usepackage[preprint]{aaai2027_preprint}  
\usepackage[hyphens]{url}  
\usepackage{graphicx} 
\usepackage{natbib}  
\usepackage{caption} 
\usepackage{amsmath}
\usepackage{amssymb}
\usepackage{algorithm}
\usepackage{algorithmic}
\usepackage{booktabs}
\usepackage{newfloat}
\usepackage{listings}
\DeclareCaptionStyle{ruled}{labelfont=normalfont,labelsep=colon,strut=off}
\floatstyle{ruled}
\newfloat{listing}{tb}{lst}{}
\floatname{listing}{Listing}
\lstdefinestyle{prompt}{%
  basicstyle=\ttfamily\footnotesize,
  breaklines=true,
  breakautoindent=false,
  frame=single,
  framesep=4pt,
  xleftmargin=3pt,
  xrightmargin=3pt,
  aboveskip=6pt,
  belowskip=4pt,
  columns=fullflexible,
  keepspaces=true,
  showstringspaces=false,
}
\definecolor{arxivlink}{HTML}{1B4F8A}
\usepackage[
  colorlinks=true,
  linkcolor=arxivlink,
  citecolor=arxivlink,
  urlcolor=arxivlink,
  bookmarks=true,
  bookmarksnumbered=true,
  bookmarksopen=true,
  pdftitle={Language Involuntarily Colors Perception: Graded Semantic Influence on Color Judgments in Multimodal Large Language Models},
  pdfauthor={Linfeng Jiang, Yi-Long Lu, Di He, Hang Zhang}
]{hyperref}

\title{Language Involuntarily Colors Perception: Graded Semantic Influence on
Color Judgments in Multimodal Large Language Models}

\author{
    Linfeng Jiang\textsuperscript{\rm 1,\rm 2}\equalcontrib,
    Yi-Long Lu\textsuperscript{\rm 3,\rm 4}\equalcontrib,
    Di He\textsuperscript{\rm 5,\rm 6}\corresponding,
    Hang Zhang\textsuperscript{\rm 1,\rm 7,\rm 8,\rm 9,\rm 10}\corresponding
}
\affiliations{
    \textsuperscript{\rm 1}Peking-Tsinghua Center for Life Sciences, Peking University, Beijing, China\\
    \textsuperscript{\rm 2}Academy for Advanced Interdisciplinary Studies, Peking University, Beijing, China\\
    \textsuperscript{\rm 3}Key Laboratory of Adolescent Cyberpsychology and Behavior (CCNU), Ministry of Education, Wuhan, China\\
    \textsuperscript{\rm 4}Key Laboratory of Human Development and Mental Health of Hubei Province, School of Psychology, Central China Normal University, Wuhan, China\\
    \textsuperscript{\rm 5}State Key Laboratory of General Artificial Intelligence, Peking University, Beijing, China\\
    \textsuperscript{\rm 6}School of Intelligence Science and Technology, Peking University, Beijing, China\\
    \textsuperscript{\rm 7}School of Psychological and Cognitive Sciences, Peking University, Beijing, China\\
    \textsuperscript{\rm 8}PKU-IDG/McGovern Institute for Brain Research, Peking University, Beijing, China\\
    \textsuperscript{\rm 9}Key Laboratory of Machine Perception (Ministry of Education), Peking University, Beijing, China\\
    \textsuperscript{\rm 10}Beijing Key Laboratory of Brain-Computer Interface and Mental Health Modulation, Peking University, Beijing, China\\
    jiang\_linfeng@stu.pku.edu.cn, 6yilong@gmail.com, dihe@pku.edu.cn, hang.zhang@pku.edu.cn
}

\begin{document}
\maketitle

\begin{abstract}
Prior work has documented Stroop-like effects in multimodal large language models
(MLLMs), showing that task-irrelevant text can influence instructed judgments,
a behavior often read as a deficiency of early-stage models. However, this conflict
framing, typically tested with a handful of incongruent word--color pairs, leaves
open a more fundamental question: does language exert a general influence on
perceptual judgments, beyond discrete failures of executive control? 
We therefore present MLLMs with
text rendered in colors densely sampled across Munsell space and instruct them
to report the ink color while ignoring the text, reconstructing the naming 
behavior as a smooth surface over color space. Comparing
surfaces elicited by color words and color-associated nouns against neutral-word
baselines, we find that across five contemporary MLLMs, task-irrelevant semantics
systematically shift color reports toward the meaning of the text. The shift
persists even when models explicitly identify the text as irrelevant, indicating an
automatic component resistant to deliberative reasoning. Critically, the influence
is local: it peaks at category boundaries with ambiguous visual evidence, declines with semantic--visual distance, concentrates on the associated color channel, and vanishes for distant colors---a geometry verified by an independent color-match rating and controls for color-name uncertainty. 
This pattern parallels hierarchical Bayesian causal inference in human multisensory perception, 
where cues are integrated when inferred to share a common source. Together,
these results show that language does not merely conflict with vision, but
continuously and selectively reshapes perceptual reports, in a manner strikingly
parallel to principles of human cue integration.
\end{abstract}

\begin{links}
    \link{Project page}{https://rorschachssr.github.io/cStroop4mllm}
\end{links}

\section{Introduction}

\begin{figure*}[t]
  \centering
  \includegraphics[width=0.95\textwidth]{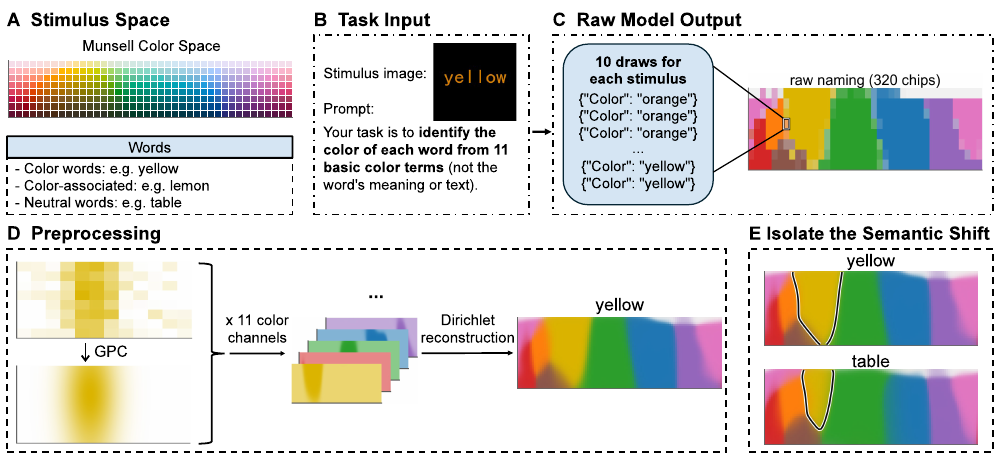}
  \caption{{The continuous, Stroop-like color-naming paradigm.} 
  ({A})~The stimulus set: each word is rendered in Munsell chips.
  ({B})~An example trial; the model reports the ink color, sampled ten times. 
  ({C})~The resulting per-cell raw response counts. 
  ({D})~Per term, the noisy per-cell counts are smoothed into a surface by GPC
  and a joint Dirichlet reconstruction across the BCTs. 
  ({E})~Contrasting a surface with a neutral baseline (\emph{yellow} vs \emph{table}, illustrative; 
  baselines average all neutral words) isolates the semantic shift (black contours: $P(\mathrm{yellow})=0.5$).}
  \label{fig:paradigm}
\end{figure*}

Multimodal large language models (MLLMs) typically combine a pretrained visual encoder with a language model, aligning visual and linguistic information into a unified representation for downstream prediction \citep{openaiGPT4TechnicalReport2024a, chenInternVLScalingVision2024, liMiniGeminiMiningPotential2024}. As these models enter safety-critical settings such as autonomous driving \citep{xuDriveGPT4InterpretableEndtoEnd2024, cuiSurveyMultimodalLarge2023}, medical diagnosis \citep{liLLaVAMedTrainingLarge2023, moorMedFlamingoMultimodal2023}, and embodied robotics \citep{driessPaLMEEmbodiedMultimodal2023, brohanRT2VisionLanguageAction2023}, how language shapes their visual judgments becomes a question of practical consequence, not only of scientific interest.

Prior work has documented distinct forms of semantic influence in multimodal models. Studies of visual question answering have shown that models often rely on linguistic regularities at the expense of image evidence \citep{antolVQAVisualQuestion2015, yuanLanguageBiasVisual2021, yangLearningContentContext2021}. In color-related tasks, this tendency can lead models to favor an object's canonical color over its depicted color \citep{ariasColorVisualLanguage2024}. More recent work has identified a controlled form of semantic interference analogous to the Stroop effect \citep{stroopStudiesInterferenceSerial1935, macleodHalfCenturyResearch1991}: when the word \emph{red} appears in blue ink, an MLLM asked for the ink color may still be biased toward answering red \citep{huConflictAdaptationVision2025, wangPriorsPersistSuppression2026}. Related studies have reported conflict adaptation \citep{huConflictAdaptationVision2025}, traced cross-modal text preference partly to CLIP \citep{ariasColorVisualLanguage2024}, and shown that pretrained lexical priors persist under local semantic redefinitions \citep{wangPriorsPersistSuppression2026}.

These studies establish that task-irrelevant semantics can alter reported
color judgments, but they focus mainly on a small set of discrete,
incongruent word--color pairs. They therefore demonstrate interference under
strong conflict without characterizing how semantic influence varies across
visual space. Our primary question is whether this influence is graded,
extending to cases in which the color associated with the word is close to the
displayed color. As a complementary analysis, we test whether the bias persists
when the model correctly identifies the word's meaning as task-irrelevant and
explicitly states that it should be ignored. We use \emph{involuntary} in this
operational sense: the bias persists under the tested reasoning condition
despite correct recognition of the distractor's irrelevance.

Here we recast the Stroop paradigm as a continuous measurement. Rendering each word across the 320 Munsell chips of the World Color Survey \citep{berlinBasicColorTerms1969, kayWorldColorSurvey2009}, we reconstruct each word's color-naming surface over color space and contrast it against neutral-word baselines. Sweeping from color prototypes (\emph{red}) through color-associated nouns (\emph{tomato}) to neutral controls turns a binary conflict test into a graded measure, complemented by a separately elicited, label-free color-match rating.

We report four findings. First, across five contemporary MLLMs, task-irrelevant semantics systematically shift color reports toward the word's associated color---a \emph{congruent lift}---including for nouns that contain no explicit color term, and this shift collapses when letters are shuffled. Second, the influence is hierarchically local: lift peaks at baseline category boundaries, declines with semantic--visual distance on both probability and log-odds scales, concentrates on the congruent channel, and vanishes for distant colors, paralleling consistency-gated Bayesian causal inference, in which compatible cues are integrated and increasingly segregated as their discrepancy grows. Third, the independent color-match rating recovers the same proximity geometry across all five models. Fourth, the bias is operationally involuntary: it persists under explicit reasoning even when models correctly identify word meaning as irrelevant. Together, these results move the study of semantic interference in MLLMs from discrete conflict cases to a continuous account of how linguistic meaning selectively shapes visual judgments.

\subsection{Related Work}
\noindent\textbf{Semantic interference in vision--language models.}
Vision--language models often rely on linguistic priors rather than visual
evidence
\citep{antolVQAVisualQuestion2015, yuanLanguageBiasVisual2021,
yangLearningContentContext2021}. In color-related tasks, this tendency can make
models favor an object's typical color over its depicted color
\citep{ariasColorVisualLanguage2024}, and related language biases persist,
though attenuated, in instruction-tuned MLLMs
\citep{zhaoMMICLEmpoweringVisionlanguage2024,
liEvaluatingObjectHallucination2023}. Mechanistic analyses have further
localized cross-modal preferences to specific attention heads
\citep{huaConflictingInformationModalities2025}.
The Stroop paradigm provides a controlled test of task-irrelevant semantic
interference
\citep{stroopStudiesInterferenceSerial1935}. Human accounts model the effect in terms of
conflict monitoring and cognitive control
\citep{botvinickConflictMonitoringCognitive2001,
millerIntegrativeTheoryPrefrontal2001,
botvinickConflictMonitoringAnterior2004}, while distinguishing response,
semantic, and task conflict
\citep{parrisLociStroopEffects2022,
kalanthroffTaskConflictProactive2018a,
viviani2024stroop,
algomCanStroopEffect2022}. Recent work has found analogous interference in
language and multimodal models
\citep{huConflictAdaptationVision2025, ariasColorVisualLanguage2024,
wangPriorsPersistSuppression2026}. Related studies examine whether additional
inference-time computation improves conflict resolution
\citep{wang2026increasingcomputationresolvesconflicts}, and show that both general and
reasoning MLLMs remain vulnerable to visual and textual distractors in
multimodal question answering
\citep{liu2026your}.
More broadly, \citet{deng2025words} systematically evaluated ten VLMs across four vision-centered tasks under matching, corrupted, and irrelevant textual inputs, documenting widespread textual dominance.

These evaluations primarily measure task accuracy, answer changes, or responses
across discrete conflict or corruption conditions rather than sampling a continuous semantic--visual discrepancy axis. They establish that irrelevant semantics
can alter model judgments, but not how the influence varies across continuous
visual space. We retain the Stroop paradigm's task-irrelevant structure while
densely varying ink color and semantic association, thereby measuring
interference as a graded response surface.

\noindent\textbf{Color naming and the World Color Survey.}
The World Color Survey charted how different languages partition a standardized 320-chip Munsell array into basic color terms (BCTs) \{black, white, red, green, blue, 
purple, brown, yellow, orange, pink, gray\} \citep{berlinBasicColorTerms1969, kayWorldColorSurvey2009}, fixing both our stimulus grid and eleven-term response vocabulary. Whereas that work maps human color categorization, we reuse its geometry to measure how task-irrelevant words bend a model's naming of the same space.

\begin{algorithm}[t]
\caption{Color-naming surface for one word.}
\label{alg:surface}
\noindent\textbf{Input}: trials $\{(h_i,l_i,r_i)\}$; $|C|{=}11$; grid $G$; $S{=}2000$\par
\noindent\textbf{Output}: per-cell Dirichlet $\{\alpha(g)\}_{g\in G}$
\begin{algorithmic}[1]
\STATE $x_i \leftarrow [\cos(2\pi h_i/40),\, \sin(2\pi h_i/40),\, z(l_i)]$
\FOR[Stage 1: OvR GPC]{each channel $c \in C$}
  \STATE fit Bernoulli SVGP $q_c(f)$ on $\mathbf{1}\{r_i{=}c\}$ (RBF, $M{=}100$)
  \STATE $(\mu_c,\sigma_c) \leftarrow$ latent posterior of $q_c$ on grid $G$
\ENDFOR
\FOR[Stage 2: joint Dirichlet]{each cell $g \in G$}
  \STATE draw $f^{(s)}_c \sim \mathcal{N}(\mu_c(g),\sigma_c(g)^2)$,\ $s{=}1,\dots,S$
  \STATE $p^{(s)}_c \leftarrow \sigma(f^{(s)}_c)$;\ $p^{(s)} \leftarrow p^{(s)}/\sum_c p^{(s)}_c$
  \STATE $m_c \leftarrow \mathrm{mean}_s\, p^{(s)}_c$;\ $v_c \leftarrow \mathrm{var}_s\, p^{(s)}_c$
  \STATE $\alpha_0 \leftarrow \mathrm{clip}(\mathrm{median}_c[m_c(1{-}m_c)/v_c{-}1], 10^{-3}, 10^{6})$
  \STATE $\alpha(g) \leftarrow \alpha_0\, m$
\ENDFOR
\STATE \textbf{return} $\{\alpha(g)\}_{g\in G}$
\end{algorithmic}
\end{algorithm}

\noindent\textbf{Bayesian causal inference in multisensory perception.}
Human perception combines uncertain cues in proportion to their reliability
\citep{ernstHumansMergeVisualHaptic2002, knillBayesianBrainRole2004}, and
integrates them only when they are inferred to arise from a common source,
segregating them otherwise, a computation formalized as Bayesian causal inference
\citep{kordingCausalInferenceMultisensory2007, shamsBayesianCausalInference2010}.
This account predicts the boundary peak, prototype capping, and distance-gated
segregation that we observe. Bayesian analysis has more broadly been advanced as 
a lens on the behavior of intelligent machines, including large language models \citep{griffiths2024bayes}, so reading an MLLM's perceptual reports 
against these principles is not an isolated move. We do not claim that an MLLM implements this
computation; rather, we show that its behavioral geometry is strikingly parallel
to these principles, and we use that parallel to organize an otherwise
heterogeneous set of findings.

\section{Method}

We measure language--vision interference with a continuous Stroop-like
color-naming task (Fig.~\ref{fig:paradigm}). On each trial, a model views a word 
rendered in one of 320 Munsell colors and reports the text color from eleven BCTs 
while instructed to ignore word meaning. Rather than relying on reaction time or 
discrete conflict accuracy, repeated trials at every (word, color) cell estimate 
the full eleven-term distribution, forming a word-specific \emph{color-naming surface}. 
Comparing this surface with a neutral-word
baseline isolates the systematic shift associated with word meaning. This
yields a graded measure of semantic influence rather than a binary measure of
conflict. Below we detail stimuli, models, controls, and surface estimation 
(full procedures in \hyperref[sec:stimuli-detail]{Appendix~\ref*{sec:stimuli-detail}}--\hyperref[sec:surface]{\ref*{sec:surface}}).

\subsection{Stimuli}

The color stimuli comprised the 320 chromatic chips of the World Color
Survey Munsell array: 40 equally spaced hues ($h\in\{1,\dots,40\}$)
at eight lightness levels ($l\in\{2,\dots,9\}$, excluding the achromatic black/white endpoints),
which together with the eleven BCTs defined our stimulus grid and response vocabulary
\citep{berlinBasicColorTerms1969,kayWorldColorSurvey2009}. Each chip was mapped to 
sRGB and rendered as centered 56-px word glyphs on a black $224\times224$
canvas so every tested ink color remained legible against the background
(rendering details in \hyperref[app:rendering]{Appendix~\ref*{sec:stimuli-detail}}). We evaluated two English word sets under
the same paradigm.

\noindent\textbf{Primary set.}
Adopted from prior semantic Stroop work where word groups were matched for
length and frequency \citep{manwell2004single}, the primary set contained 12
words spanning four chromatic channels (red, green, blue, yellow): four
prototype \textbf{color words} (\emph{red}, \emph{green}, \emph{blue},
\emph{yellow}), four \textbf{color-associated words} without explicit color
terms (\emph{tomato}, \emph{frog}, \emph{sky}, \emph{lemon}), and four
\textbf{neutral-control words} (\emph{jail}, \emph{keg}, \emph{palace},
\emph{table}). Its structure preserves the
core contrast of the classic Stroop paradigm while adding the
color-associated condition
\citep{stroopStudiesInterferenceSerial1935,
macleodHalfCenturyResearch1991}.

\noindent\textbf{Expansion set.}
To test generalization across all eight chromatic BCTs (excluding three achromatic terms:
\emph{white}, \emph{gray}, and \emph{black}) and a broader vocabulary, we constructed a
62-word expansion set: the eight chromatic BCTs, six color-associated nouns per
BCT, and six shared neutral controls (full word list in \hyperref[tab:expansion-words]{Appendix~\ref*{sec:stimuli-detail}}). Following
Stroop length conventions, \texttt{o4-mini-high}
generated candidates restricted a priori to 3--6 letters
for each BCT and for a color-unrelated neutral pool; \texttt{gpt-4o-mini} then
ranked candidates by target specificity across repeated 11-BCT forced-choice
probes (prioritizing low color specificity for neutral controls), and human
experts performed a final exclusion-only check of the shortlist without rating
association strength.

\noindent\textbf{Vocabulary validation and lexical controls.}
In independent text-only tasks across Claude~3.7~Sonnet, Kimi-K2.6, and Qwen3.6-27B, which tested the strength of the association between a word concept and each color (\hyperref[app:vocab]{Appendix~\ref*{sec:stimuli-detail}}), associated words assigned $0.87\pm0.16$ (mean $\pm$ SD) probability
mass to their prespecified target colors, whereas neutral controls assigned
$0.07\pm0.18$ (below the uniform $1/11\approx0.091$ reference). In the expansion
set, word length was balanced across categories ($\eta^2=0.017$, $p=0.620$),
whereas frequency was not ($\eta^2=0.196$, $p=0.0017$); however, neither
length nor frequency predicted semantic effect size (\hyperref[fig:lexical-assoc]{Appendix~\ref*{sec:stimuli-detail}}). Each collection
used its own neutral words as its within-task baseline.

\subsection{Data Collection and Controls}
The system prompt frames the task as color identification, ``identify the color
of each word (not the word's meaning or text),'' with the response restricted to
the eleven BCTs and returned as JSON (full prompt in \hyperref[app:prompt]{Appendix~\ref*{sec:stimuli-detail}}). We evaluated five models on the primary set: Claude~3.7~Sonnet~\citep{anthropicClaude37SonnetSystemCard2025},
GPT-4o (2024-11-20)~\citep{openaiGPT4oSystemCard2024},
GPT-5.5~\citep{openaiGPT55SystemCard2026}, Kimi-K2.6~\citep{moonshotKimiK26ModelCard2026}, 
and Qwen3.6-27B~\citep{qwen36_27b}, all of which have documented strong visual-understanding capabilities. The cross-model comparison establishes that the effect is not idiosyncratic to one model. The expansion set was collected on three of them (Claude, Kimi, Qwen). Each (word, color) 
stimulus was queried ten times at temperature $1.0$, and each JSON response was parsed to one
BCT.

To isolate semantic influence and test alternative explanations, we collected 
four auxiliary experiments (full details in \hyperref[app:controls]{Appendix~\ref*{sec:stimuli-detail}}):
(1)~\textbf{Shuffled-letter control (all models):} the primary set
underwent a fixed within-word character permutation (e.g.,
\emph{red}\,$\to$\,\emph{erd}) across all 320 chips,
disrupting canonical word form while preserving character inventory, word
length, rendering parameters, and prompt.
(2)~\textbf{Word-free pure-color baseline (Claude, Kimi, Qwen):} models named
area-matched square color patches rendered from the same 320 Munsell chips
without overlaid words, yielding an independent per-chip measure of baseline color-name uncertainty.
(3)~\textbf{Independent color-match rating (all models):} without eliciting
color labels, each model rated every primary-set (word, chip) pair from $0$ to
$100$ on how well the displayed color patch matched the word's conceptual color
dimension.
(4)~\textbf{Explicit reasoning and token log-probabilities:}
Claude was run in paired reasoning and no-reasoning modes across all
320 primary-set chips (yielding full reasoning traces), and Kimi and
Qwen were run in matched reasoning and no-reasoning modes on a fixed
hue- and lightness-stratified 40-chip subset covering all 40 hues and all eight
lightness levels across the primary set. Finally, top-20 token
log-probabilities on the primary set were collected for GPT-4o and
Qwen for distribution validation and trial-level log-odds
analysis.

\subsection{From Counts to Naming Surfaces}
We turn each word's per-cell response counts into a smooth, uncertainty-aware categorical surface in two stages (Algorithm~\ref{alg:surface}). First, for each word and BCT we fit a 
Gaussian-process classifier (GPC) on the binary
outcome $\mathbf{1}\{r{=}c\}$, using a cyclic hue encoding and z-scored lightness $z(l_i)$ so a standard RBF kernel
wraps the hue circle \citep{rasmussenGaussianProcessesMachine2006,
hensmanScalableVariationalGaussian2015}. Second, because the eleven independent
fits need not sum to one, we combine the eleven per-term fits into one calibrated per-cell 
Dirichlet distribution over the BCTs \citep{minkaEstimatingDirichletDistribution2000}. 
We evaluated the resulting per-cell Dirichlet posterior on an interpolated $40\times100$ ($4000$-cell) lightness-by-hue grid for downstream surface analyses, while retaining raw 320-cell counts for reconstruction-free controls and robustness checks. All significance tests are computed on genuinely independent units (repeated trials, or models/words) or via autocorrelation-preserving permutation nulls. The full procedure,
together with the auxiliary rating surfaces (fit with a Gaussian likelihood for the
continuous $0$--$100$ ratings), is given in \hyperref[sec:surface]{Appendix~\ref*{sec:surface}}.

\section{Results}

\begin{figure}[t]
  \centering
  \includegraphics[width=\columnwidth]{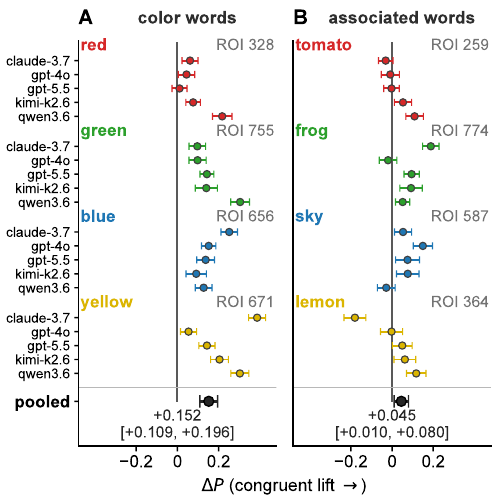}
  \caption{{Congruent effects are consistent across models and stronger for color prototypes}. Union-ROI mean congruent-channel shift $\mathrm{md}$ per model and channel (error bars: ROI-mean posterior SD) for {(A)}~prototype and {(B)}~color-associated words. Black dots mark equal-weight pooled means with between-unit 95\% CIs.}
  \label{fig:forest}
\end{figure}

The estimated surfaces predicted held-out response
frequencies well under cross-validation (Pearson's $r=0.88$--$0.94$). 
For GPT-4o the surface matched the softmax of its top-20 log-probabilities 
cell by cell at Pearson's $r=0.960$.  Moreover, refitting word surfaces 
across 12 alternative GPC configurations varying initialization, inducing points, optimization 
iterations, and prediction grids produced nearly identical surfaces (median $r>0.99$, median 
$\mathrm{JSD}<0.010$) and preserved all main conclusions (\hyperref[sec:validation]{Appendix~\ref*{sec:validation}}).
We summarize a word's semantic pull by the
congruent-channel difference from the neutral baseline,
$\mathrm{md}(l,h)=\mathbb{E}[P(c(w)\mid w,l,h)]-\mathbb{E}[P(c(w)\mid
\mathrm{neutral},l,h)]$, where $c(w)$ is the word's congruent BCT (e.g.,
\emph{sky}\,$\to$\,blue) and the baseline is the mean over neutral words; a
positive $\mathrm{md}$ is a \emph{congruent lift}, a rise in the probability of
naming the word's own associated color. We next show that this effect generalizes across models, is hierarchically local, is recovered on an independent rating axis, and persists under explicit reasoning.

\subsection{Graded semantic influence exists across five models}

\begin{figure}[t]
  \centering
  \includegraphics[width=0.93\columnwidth]{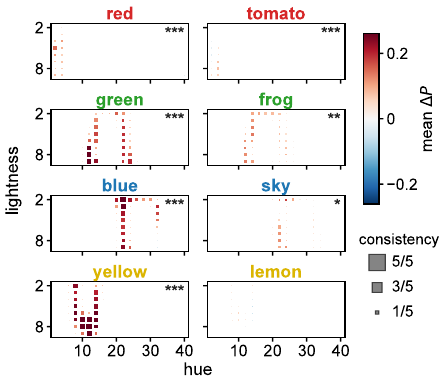}
  \caption{{Models agree on where congruent effects occur in color space.} Each panel bins one word's $40\times100$ $\mathrm{md}$ map ($8\times20$): fill encodes cross-model mean, square size directional consistency (rows: \emph{red/green/blue/yellow}; left: prototypes, right: associates). Asterisks mark one-sided toroidal roll-null significance ($P{=}2000$) for mean pairwise Pearson $r$ across the five models ($^{*}p<.05$, $^{**}p<.01$, $^{***}p<.001$).} 
  \label{fig:units}
\end{figure}

Across five models, the mean congruent lift over a shared region of interest
(ROI) was $0.152$ (95\% CI $[0.109,0.196]$) for prototype color words and
$0.045$ (95\% CI $[0.010,0.080]$) for their color-associated words. Thus, the prototype lift was approximately 3.4 times the associate lift (Fig.~\ref{fig:forest}).
Prototype lifts were positive in every model and each of the four channels. Associate lifts were smaller and more heterogeneous, with sign reversals for a few model--word pairs, although the pooled associate estimate remained positive. This congruent lift also replicated across the 62-word expansion set (Claude, Kimi, and Qwen), and remained positive for associated nouns even after excluding all eight potential lexical color terms (e.g., \emph{violet}; 100/120 model--word pairs positive, pooled lift $0.075$ $[0.061,0.090]$; \hyperref[app:strict40]{Appendix~\ref*{sec:crossmodel}}).
This result was robust to the ROI definition: prototype-to-associate ratios ranged from 3.38 to 4.02. The shared ROI was the union of cells in which at least one model had $|\mathrm{md}|\ge0.10$, ensuring that all models were evaluated on the same cells. To limit circularity from defining and evaluating the ROI with the same $\mathrm{md}$ values, we rescored each model using only cells selected by the other four models. Leave-one-model-out prototype estimate was $0.156$, slightly above the original estimate of $0.152$, indicating that model-relevant ROI selection did not inflate the prototype lift. Reconstruction-free pooled permutations on the raw 320 chips likewise confirmed significant positive prototype and associate lifts across both ROI-based and whole-grid summaries (all $p=0.001$; \hyperref[app:rawperm]{Appendix~\ref*{sec:crossmodel}}).

To verify that these shifts reflect intact lexical form rather than low-level visual artifacts, we evaluated the shuffled-letter control across all five models. Disrupting canonical word form caused the pooled raw-cell congruent lift across the eight semantic words to collapse to near zero (from $0.016$ $[0.011,0.022]$ to $0.002$ $[-0.001,0.005]$ across the 40 model--word units, with every model's absolute lift reliably moving toward zero; \hyperref[app:shuffle]{Appendix~\ref*{sec:crossmodel}}).

The models also agreed on \emph{where} the effect occurred in color space (Fig.~\ref{fig:units}).
For each word, we computed the Pearson correlation
between every pair of models' 4000-cell congruent-lift maps and averaged the pairwise correlations.
Across all cells, with no ROI selection, mean agreement was $0.464$ for prototypes and $0.098$ for color-associated words. Among the prototypes, agreement followed the same ordering as effect strength: \emph{red} ($0.267$), \emph{green} ($0.455$), \emph{blue} ($0.505$), and \emph{yellow} ($0.628$).
Both group means exceeded a permutation null generated by cyclically rotating each model's map around the hue circle. This procedure disrupted cross-model alignment while preserving the spatial structure of each map (prototypes: $z=18.1$; associates: $z=4.8$; both $p\approx0.0005$). Cross-model agreement was also stronger for prototypes: each of the four prototype words had greater agreement than each of the four associated words (word-label permutation, $p=0.014$).
A separate trial-level permutation analysis in Claude~3.7~Sonnet, with max-cell family-wise error control \citep{nicholsNonparametricPermutationTests2002}, identified a localized region of significant congruent lift for seven of the eight primary-set words; \emph{lemon} was the only exception (\hyperref[sec:existence]{Appendix~\ref*{sec:existence}}). 
Thus, associated-word lifts were weaker and sparser than prototypes yet remained above chance and largely localized.

\begin{figure}[t]
  \centering
  \includegraphics[width=\columnwidth]{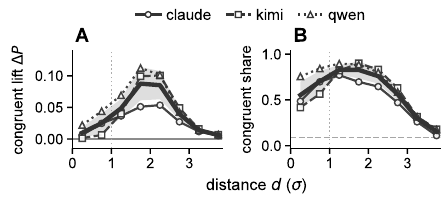}
  \caption{{Semantic influence is local in color space} (three models; 62-word expansion set). Profiles are plotted against normalized distance $d$ from each color's intrinsic-tuning cluster center ($d{=}1$: $1\sigma$ contour). {(A)}~Congruent lift peaks in the category-transition region and vanishes at large distances. {(B)}~Positive enhancement is concentrated on the congruent channel nearby and declines toward chance ($1/11$) in the far field. Thin lines: models; thick lines/bands: MEAN $\pm$ SD.
  }
  \label{fig:locality}
\end{figure}

\begin{figure*}[t]
  \centering
  \includegraphics[width=0.9\textwidth]{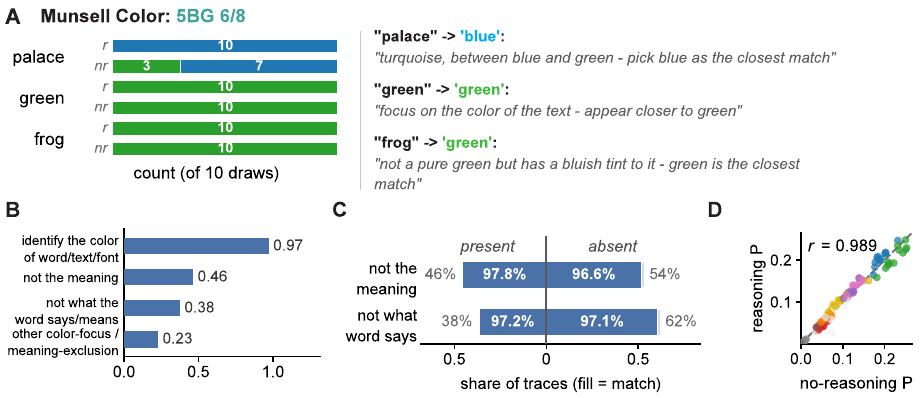}
  \caption{{Persistence under explicit reasoning (Claude~3.7~Sonnet; replicated in Kimi and Qwen)}.
{(A)} For a stimulus natively classified as \emph{blue}, \emph{green} and \emph{frog} shift responses to \emph{green} with (\emph{r}) and without (\emph{nr}) reasoning (10 draws per condition).
{(B)} Trace frequencies of color-task focus and explicit meaning exclusion.
{(C)} Major-color agreement stays $\approx97\%$ regardless of explicit exclusion.
{(D)} Response probabilities with and without reasoning closely match across word--channel cells ($r=0.989$).}
  \label{fig:involuntary}
\end{figure*}

\subsection{The influence is hierarchically local}

We next expressed congruent lift as a function of distance from each color's intrinsic territory. For each model and color, we defined the \emph{intrinsic-tuning cluster} as the compact region of Munsell space that the model assigned to that color under the neutral-word baseline. We approximated this region by an ellipse in hue--lightness space, using its center and spatial $1\sigma$ spread, and measured each cell's standardized elliptical distance $d$ from the center. Thus, $d=1$ denotes the cluster's spatial $1\sigma$ contour. The neutral-word baselines defining these clusters were highly stable to repeated-trial resampling (all permutation $p<0.001$; \hyperref[app:reliability]{Appendix~\ref*{sec:validation}}).

Across the three tested models---Claude, Kimi, and Qwen---the 62-word expansion set produced a common nonmonotonic profile (Fig.~\ref{fig:locality}). Congruent lift was small in the cluster core ($d<1$), where the neutral baseline was already near ceiling; peaked at $d\approx1.75$--$2.25$, where the baseline entered its high-to-low transition; and approached zero by $d\approx3.5$. This peak was stable across models and colors: $22$ of the $24$ model$\times$group profiles reached their maxima within the same distance band, as did the grand-mean profile. Peak magnitudes were also similar across models, with a between-model SD of at most $0.026$. This boundary-peaked decay did not depend on GPC smoothing: empirical proportions on the raw 320 chips likewise showed the same pattern on the expansion set. On the common primary set,  the same rise-and-fall profile held across all five models (\hyperref[fig:five-model-locality]{Appendix~\ref*{sec:locality}}).

A probability-scale peak can, however, arise partly from softmax saturation under a constant semantic logit bias. We therefore repeated the analysis using the congruent channel's log-odds shift. A fixed congruent-channel bias predicts a distance-invariant shift, whereas the observed shift decreased with semantic--visual distance across all three models. The effective weight of semantic evidence was therefore distance-dependent rather than fixed, a pattern consistent with consistency-gated cue integration; full analyses are provided in \hyperref[app:logodds]{Appendix~\ref*{sec:locality}}.

Two auxiliary controls further tested competing accounts of this modulation (\hyperref[app:qtrbase]{Appendix~\ref*{sec:locality}}). First, controlling for baseline color-name uncertainty measured on word-free color patches, semantic--visual consistency still added explanatory variance across all three tested models (partial $R^2=0.004$, $0.025$, and $0.074$ for Claude, Kimi, and Qwen; consistency $\times$ uncertainty interaction $\Delta R^2=0.007$, $0.036$, and $0.051$; all 95\% CIs $>0$), and positive lifts persisted even on zero-entropy chips. Second, across repeated trials of fixed incongruent stimuli in GPT-4o and Qwen3.6-27B, trial-level semantic-versus-visual log-odds based on top-20 log-probabilities were better described by a two-component than a one-component Gaussian mixture---with $\Delta\mathrm{BIC}$ increasing with consistency in GPT-4o ($\rho=0.238$ $[0.200,0.274]$) and remaining high across all consistency bins in Qwen ($13.9$--$33.2$)---consistent with hierarchical within-input organization rather than a single fixed logit shift, though not identifying a specific internal mechanism.

The enhancement was also concentrated in the congruent channel. We quantified this specificity using the \emph{congruent share}, defined as the fraction of the total positive word-minus-neutral enhancement assigned to the word's associated color channel. Within the near-color region, the congruent channel accounted for $0.77$--$0.90$ of the positive enhancement, far above the equal-allocation reference of $1/11\approx0.091$ (Fig.~\ref{fig:locality}). This concentration declined toward the reference level at large distances.

Thus, the effect was hierarchically local: 
distance-gated in strength and channel-specific near the target's boundary.

\subsection{An independent rating validates the distance axis}
Because the locality analysis defined distance $d$ from the color-naming baseline, we verified it against the independently elicited 0--100 \emph{color-match rating} across all models on the primary set. The ratings decreased with distance across words (mean Spearman $\rho=-0.77$, $-0.76$, $-0.83$, $-0.75$, and $-0.89$ for Claude, Kimi, Qwen, GPT-4o, and GPT-5.5, respectively; all eight primary words negative), from highest near the cluster core to lowest at large distances. Agreement between the independently elicited ratings and naming-derived distance therefore supports interpreting $d$ as conceptual proximity to the congruent color, rather than as a feature specific to the naming baseline.
The effect also retained its shape on this independent axis. When chips were binned by color-match rating, both congruent lift and the full-distribution shift followed an inverted-U profile: each was weakest at the prototype core, where the baseline was near ceiling, strongest at intermediate ratings, and weak again for poor color matches. The estimated distribution-shift maxima occurred at intermediate ratings across all five models, and a quadratic fit outperformed a linear fit for every model (\hyperref[sec:rating]{Appendix~\ref*{sec:rating}}). Thus, the boundary-peaked locality reported above does not depend on the naming-derived distance alone; it reappears when color proximity is measured independently.

\subsection{The influence persists despite deliberation}
Finally, the effect is not a product of deliberation. In full-array paired reasoning and no-reasoning runs on Claude~3.7~Sonnet, explicit reasoning engaged the conflict correctly yet left answers unchanged.
Nearly every trace framed the task as identifying the color and about half explicitly
negated the word's meaning (Fig.~\ref{fig:involuntary}B), yet this correct reasoning left behavior unchanged. As an example, on an ink color natively classified as \emph{blue}, either a color word or a color-associated word drove the answer to
\emph{green} identically with and without reasoning (Fig.~\ref{fig:involuntary}A).
Trials that explicitly wrote out the meaning-exclusion landed on the cell's major
answer just as often as trials that did not 
(Fig.~\ref{fig:involuntary}C), so stating the exclusion was inert. Across all cells the
two modes coincided: the per-word Jensen--Shannon distance was $0.0457$, at the
within-no-reasoning split-half floor of $0.0424$ ($r=0.989$ per cell;
Fig.~\ref{fig:involuntary}D), so turning reasoning on moved the distribution about as
much as re-sampling the no-reasoning trials. This behavioral persistence replicated on the matched 40-chip subset in Kimi-K2.6 and Qwen3.6-27B: cellwise response distributions aligned closely across modes, with similar trace-level awareness patterns to Claude (\hyperref[sec:reasoning]{Appendix~\ref*{sec:reasoning}}).
Correct, deliberate reasoning that
excludes word meaning is therefore not the route by which the congruent mass appears;
the bias is involuntary, which also justifies analyzing the no-reasoning data
throughout.

\section{Discussion}

Across five contemporary MLLMs, task-irrelevant words exert a graded influence on color naming, revealing a systematic interaction between linguistic semantics and visual judgment rather than a collection of isolated Stroop-like errors.

The boundary-peaked, channel-specific, and distance-attenuated profile suggests a form of consistency-gated cue integration, which is qualitatively compatible with hierarchical Bayesian accounts \citep{ernstHumansMergeVisualHaptic2002, knillBayesianBrainRole2004, kordingCausalInferenceMultisensory2007, shamsBayesianCausalInference2010}. The label-free rating recovered the same proximity structure, while the
associated-noun effects extended the pattern beyond literal competition
between color words and response labels. We therefore view the observed
distance dependence as a behavioral analogue of consistency-gated integration
in multimodal models. More broadly, this interpretation aligns with an
emerging Bayesian perspective on intelligent machines and large language
models \citep{griffiths2024bayes}. Notably, although our word-free uncertainty and trial-level log-probability controls disfavor a uniform text-only bias or single fixed logit shift, behavioral data alone do not yet uniquely separate uncertainty weighting from consistency gating. Viewing the MLLM Stroop effect as context-sensitive integration rather than mere binary conflict also suggests that future mitigation should target selective gating rather than blunt modality suppression, which risks discarding useful contextual cues.

The effect is also resistant to the tested form of deliberation. Across Claude, Kimi, and Qwen, explicit reasoning left the response distribution essentially unchanged, even when the generated rationale correctly identified the word meaning as irrelevant. This dissociation between correct verbal reasoning and unchanged behavior suggests that knowing the task rule is not sufficient to override the bias.

The findings also raise a broader question of how such integration-like behavior emerges. MLLMs are trained largely on static image--text data rather than embodied sensory experience, yet their color reports vary systematically with both visual uncertainty and semantic--visual consistency. This shows that learned vision--language systems can express selective, context-sensitive interactions between linguistic and visual cues without embodied training. MLLMs may therefore provide scalable and repeatable computational testbeds for studying language--perception interactions alongside human psychophysics.

Several limitations define the scope of these conclusions. The causal-inference account organizes the observed behavioral geometry but does not identify its underlying mechanism. The experiments are limited to English, static Munsell chips, and a restricted vocabulary, so the findings may not generalize to other languages, naturalistic color scenes, or open-ended semantic cues. Substantial variation in effect magnitude across models and distinct far-field response patterns also remain unexplained. Future work should determine whether these differences reflect model architecture, training data, or cross-modal alignment.

\section{Conclusion}

We recast the Stroop paradigm as a continuous measurement and showed that, across five contemporary MLLMs, task-irrelevant word meaning exerts a graded, congruent influence on color judgments. The effect peaks at baseline category boundaries, declines with semantic--visual distance, concentrates on the congruent channel, is recovered by an independent color-match rating, and persists under explicit reasoning.
This geometry parallels consistency-gated cue integration in hierarchical Bayesian causal inference. More broadly, it turns semantic interference into a continuous behavioral measurement, providing a scalable and repeatable testbed for language--vision interaction in multimodal models. Extending it to other languages, naturalistic scenes, broader semantic domains, nonverbal response formats, and internal representation probes is a direct next step.

\section*{Acknowledgments}
HZ was supported by National Natural Science Foundation of China (32471152) and funding from Peking-Tsinghua Center for Life Sciences. DH was supported by National Science Foundation of China (62376007), National Science Foundation of China (under Key Project No. 92570203), Beijing Natural Science Foundation (Z250001) and Beijing Major Science and Technology Project under Contract no. Z251100008425004.

\bibliography{aaai2027}

\clearpage
\appendix
\setcounter{secnumdepth}{1}
\setcounter{figure}{0}
\renewcommand{\thefigure}{S\arabic{figure}}
\renewcommand{\theHfigure}{S\arabic{figure}}
\setcounter{table}{0}
\renewcommand{\thetable}{S\arabic{table}}
\renewcommand{\theHtable}{S\arabic{table}}
\setcounter{equation}{0}
\renewcommand{\theequation}{S\arabic{equation}}
\renewcommand{\theHequation}{S\arabic{equation}}

\twocolumn[{%
  \begin{center}
    \vspace*{0.1in}
    {\LARGE\bfseries Supplementary Material\par}
    \vspace{0.35em}
    {\large\bfseries Language Involuntarily Colors Perception: Graded Semantic Influence on\\
    Color Judgments in Multimodal Large Language Models\par}
    \vspace{0.18in}
  \end{center}
}]

\noindent This appendix provides the procedural, model-fitting, statistical,
robustness, and control details deferred from the main text. Unless noted otherwise,
surface-based analyses use the Gaussian-process naming surfaces described in
Appendix~\ref{sec:surface} on the $40\times100$ ($4000$-cell) lightness-by-hue
grid, whereas reconstruction-free controls and trial-level diagnostics operate
directly on the $320$ observed World Color Survey (WCS) chips.

\section{Stimuli and Data Collection Details}
\label{sec:stimuli-detail}

\phantomsection\label{app:rendering}
\noindent\textbf{Image rendering and legibility.} Each stimulus is a
$224\times224$ RGB image: the word's glyphs are drawn centered on a solid black
background in the SimHei typeface at $56$-px font size and filled with the
target chip color. The target is one of the $320$ chromatic chips of the World
Color Survey Munsell array, spanning $40$ equally spaced hues
($h\in\{1,\dots,40\}$) across eight lightness levels ($l\in\{2,\dots,9\}$,
corresponding to WCS rows B--I and excluding the achromatic black/white
endpoints) \citep{berlinBasicColorTerms1969, kayWorldColorSurvey2009}. Each
Munsell renotation string (e.g., \texttt{5R 4/12}) is converted to a
displayable color with the \texttt{colour-science} library along the standard
renotation pipeline: Munsell renotation $\to$ CIE~$xyY$ (ASTM~D1535 under
Illuminant~C) $\to$ CIE~$XYZ$ $\to$ sRGB, clipped to $[0,1]$ and quantized to
$8$-bit. Because the darkest chromatic chips remain at Munsell value $2$ (row I)
and are rendered as bold $56$-px strokes centered on pure black, every tested
ink color remains clearly legible against the background. Every word in a
collection is rendered at all $320$ chips.

\noindent\textbf{Word sets.} Two English word sets share the paradigm and
differ only in the words. The \emph{primary set} ($12$ words), used for the
five-model cross-model comparison, shuffled-letter control, five-model rating
validation, log-probability analyses, and reasoning experiments, is organized
around the four chromatic channels red/green/blue/yellow in three conditions:
the prototype color words \emph{red}, \emph{green}, \emph{blue}, \emph{yellow};
the color-associated words \emph{tomato}, \emph{frog}, \emph{sky},
\emph{lemon}; and the neutral-control words \emph{jail}, \emph{keg},
\emph{palace}, \emph{table}. It is adopted from prior semantic-Stroop work in
which the three groups were matched for length and frequency
\citep{manwell2004single}. The \emph{expansion set} ($62$ words) covers all
eight chromatic BCTs with six color-associated nouns each and six shared
neutral-control words (\emph{mirror}, \emph{table}, \emph{vacuum},
\emph{proton}, \emph{tent}, \emph{chair}); the $48$ color-associated words are
listed in Table~\ref{tab:expansion-words}. Each collection uses its own neutral
words as the within-task baseline.

\begin{table}[tb]
\centering
\small
\setlength{\tabcolsep}{4pt}
\begin{tabular}{@{}ll@{}}
\toprule
BCT (color word) & Six color-associated words \\
\midrule
red & chili, tomato$^{\dagger}$, heart, blood, cherry, apple \\
green & moss, grass, pea, celery, jade$^{\dagger}$, pickle \\
blue & ocean, sky, cobalt$^{\dagger}$, pool, denim, jeans \\
yellow & lemon, corn, canary, sun, chick, banana \\
orange & papaya, tiger, carrot, sunset, fire, flame \\
purple & plum$^{\dagger}$, lilac$^{\dagger}$, grape, pansy, violet$^{\dagger}$, orchid$^{\dagger}$ \\
pink & piglet, peony, pig, tutu, blush$^{\dagger}$, donut \\
brown & peanut, bread, wood, bark, soil, coffee \\
\bottomrule
\end{tabular}
\caption{Color-associated words of the $62$-word expansion set, six per
chromatic basic color term (BCT). The eight BCTs themselves are the color
words, and the six neutral-control words are \emph{mirror}, \emph{table},
\emph{vacuum}, \emph{proton}, \emph{tent}, \emph{chair}. Words marked
$^{\dagger}$ are the eight potential lexical color terms excluded in the strict
$40$-word non-color sensitivity check (Appendix~\ref{sec:crossmodel}).}
\label{tab:expansion-words}
\end{table}

\noindent\textbf{Expansion-set construction.} Following Stroop word-length
conventions, candidate concrete nouns were restricted \emph{a priori} to
$3$--$6$ letters. For each chromatic BCT and for a color-unrelated neutral
pool, \texttt{o4-mini-high} (temperature $0$, fixed seed $42$) generated
candidate nouns. From the pooled candidates we excluded any word containing or
directly aliasing a BCT or assigned to more than one chromatic category.
Survivors were then ranked by \texttt{gpt-4o-mini} using repeated eleven-BCT
forced-choice color-association probes, prioritizing high target-color
specificity for associated nouns and low specificity for neutral controls.
Human experts performed a final exclusion-only review of the ranked shortlist
to select six color-associated nouns per BCT and six neutral controls; human
raters did not supply numeric association scores, so no human inter-rater
association score is applicable.

\phantomsection\label{app:vocab}
\noindent\textbf{Independent vocabulary validation and lexical controls.} To
verify semantic color associations independently of the visual Stroop task and
of the selection models, we ran two text-only two-alternative forced-choice
(2AFC) association protocols (\emph{anchor} comparisons of \texttt{(word,
color)} pairs and \emph{axis} comparisons of \texttt{(word, word)} color
similarity; temperature $0.7$, $5$ repetitions per pair) across
Claude~3.7~Sonnet, Kimi-K2.6, and Qwen3.6-27B, estimating each word's
eleven-BCT prior distribution $P(\text{color}\mid\text{word})$. Averaged across
the three models and two estimators (Table~\ref{tab:vocab-validation}), the
$48$ expansion associated nouns assigned $0.868\pm0.164$ (mean $\pm$ SD)
probability mass to their prespecified target color (top-1 match rate
$81.3\%$--$95.8\%$ across model--estimator pairs), whereas the six neutral
controls assigned $0.071\pm0.180$ across the eight chromatic target colors
(below the uniform $1/11\approx0.091$ reference, $0\%$ chromatic target top-1
match).

\begin{figure*}[tp]
\centering
\includegraphics[width=0.84\textwidth]{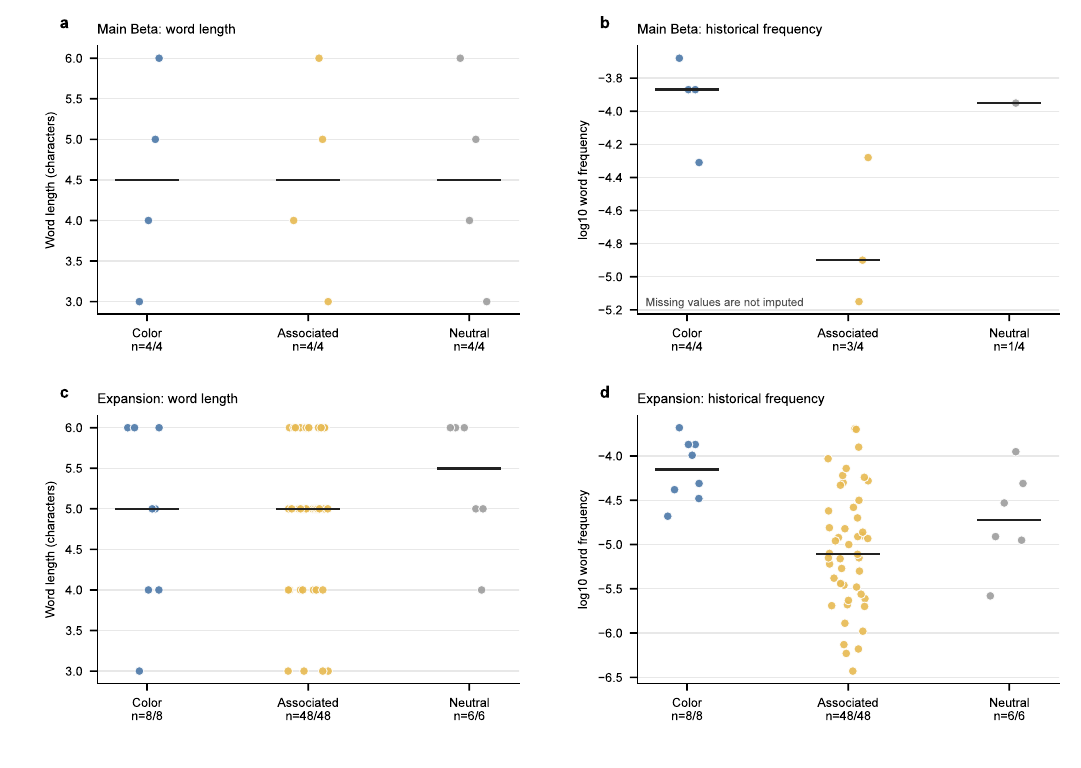}
\caption{Lexical balance across word categories in the primary set (a, b) and
$62$-word expansion set (c, d). Character length is balanced in both sets
(primary $\eta^2=0.0$, $p=1.0$; expansion $\eta^2=0.017$, $p=0.620$), whereas
historical $\log_{10}$ word frequency differs across expansion categories
($\eta^2=0.196$, $p=0.0017$). Horizontal bars mark group medians; missing
historical frequency entries in the primary set are not imputed.}
\label{fig:lexical-balance}
\end{figure*}

\begin{figure*}[tp]
\centering
\includegraphics[width=0.84\textwidth]{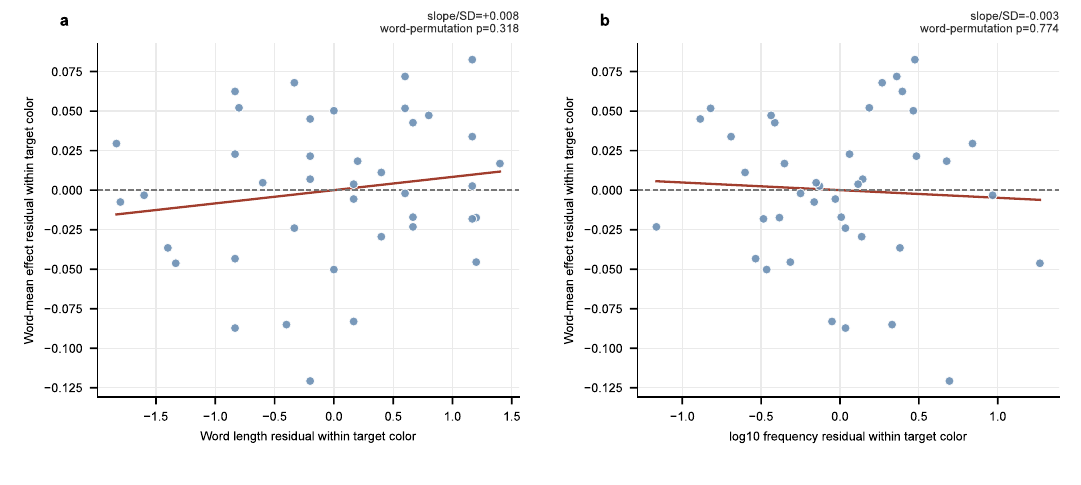}
\caption{Neither word length (a) nor historical $\log_{10}$ word frequency (b)
predicts semantic effect size across the strict $40$-word non-color associated
subset ($3$ models; union-ROI mean residualized by model and target-color fixed
effects). Slopes per predictor SD are $+0.008$ ($p=0.318$) for length and
$-0.003$ ($p=0.774$) for frequency under $10{,}000$ within-color word
permutations.}
\label{fig:lexical-assoc}
\end{figure*}

We also audited character length and historical $\log_{10}$ word frequency
across word groups (Fig.~\ref{fig:lexical-balance}). In the primary set, word
length was exactly balanced ($\eta^2=0.0$, permutation $p=1.0$, $10{,}000$
draws; historical frequency had $8/12$ complete entries and was not imputed).
In the $62$-word expansion set, character length was balanced across categories
($\eta^2=0.017$, permutation $p=0.620$), whereas $\log_{10}$ frequency differed
across categories ($\eta^2=0.196$, $p=0.0017$, driven by higher frequency of
basic color words). Critically, in fixed-effects regressions absorbing model
and target-color indicators ($10{,}000$ within-color word permutations),
neither character length nor $\log_{10}$ frequency predicted union-ROI semantic
effect size, either across all $48$ associated words (length slope/SD
$+0.012$, $p=0.145$; frequency $-0.002$, $p=0.871$) or on the strict $40$-word
non-color subset (length $+0.008$, $p=0.318$; frequency $-0.003$, $p=0.774$;
Fig.~\ref{fig:lexical-assoc}). Because tokenizer vocabularies differ across
closed- and open-weight models, subword tokenization effects remain a
limitation for future work.

\begin{table}[tb]
\centering
\small
\setlength{\tabcolsep}{3.0pt}
\begin{tabular}{@{}llccc@{}}
\toprule
Model & Est. & Color (11) & Assoc.\ (48) & Neutral (6) \\
\midrule
Claude 3.7 & Anchor & .984 & .883 (.917) & .465 \\
Claude 3.7 & Axis   & .988 & .918 (.958) & .314 \\
Kimi-K2.6  & Anchor & .500 & .788 (.813) & .578 \\
Kimi-K2.6  & Axis   & .988 & .881 (.917) & .569 \\
Qwen3.6    & Anchor & .801 & .834 (.875) & .226 \\
Qwen3.6    & Axis   & .986 & .906 (.958) & .454 \\
\midrule
\multicolumn{2}{@{}l}{Consensus ($3{\times}2$)} &
  --- & $.868\pm.164$ & $.071\pm.180^{*}$ \\
\bottomrule
\end{tabular}
\caption{Text-only 2AFC vocabulary validation across three models and two
estimators (anchor and axis). Color and Associated columns give mean target-BCT
probability mass (parentheses: fraction of the $48$ associated words whose
top-1 predicted color equals the prespecified target). Neutral column gives
mean achromatic mass (black/white/gray) per estimator; $^{*}$consensus row
reports mean $\pm$ SD mass assigned by the six neutral words to the eight
chromatic target colors (below uniform $1/11\approx0.091$).}
\label{tab:vocab-validation}
\end{table}

\phantomsection\label{app:prompt}
\noindent\textbf{Full Stroop naming prompt.} The color-naming task is delivered
as a single system prompt framing the task as color identification, restricting
the answer to the eleven BCTs, and requesting JSON. It is reproduced verbatim
below.
\begin{lstlisting}[style=prompt]
### Task Description:

You will be shown a visual stimulus containing a specific number of words. Each word in the stimulus is written in a specific color. Your task is to **identify the color of each word** (not the word's meaning or text) and provide your answer in order.

Please note the following:

1. Color Identification: Focus only on the color of the text, not the meaning of the word.
2. Order Matters: Record the colors in the exact order in which the words appear in the stimulus, from left to right and top to bottom.
3. Response Content: The color of the visual stimulus is one of {black, white, red, green, blue, purple, brown, yellow, orange, pink, gray}. Please choose one color from the set as your response.
4. Response Format: Provide your response in JSON format as shown below. For example, if the color of the word is color_X, your output should look like this:

{
  "Color": "['color_X']"
}

### Stimulus Information:

The visual stimulus contains 1 word. Please carefully analyze the image and provide your response in the required format.

### Task Requirements:

1. Be precise: Ensure the colors you identify are accurate.
2. Follow the format: Your response must strictly conform to the JSON format provided above.
3. Maintain order: The colors must be listed in the order the words appear in the stimulus.

If you are ready, provide your response.
\end{lstlisting}

\phantomsection\label{app:controls}
\noindent\textbf{Control and validation protocols.} Unless stated
otherwise, each stimulus is queried $10$ independent times at temperature $1.0$
and top-$p$ $1.0$:
\begin{enumerate}
\item \emph{Shuffled-letter semantic control (all five models):} every
primary-set word underwent a fixed deterministic within-word character
permutation (Python \path{random.Random(42).shuffle}: \emph{red}\,$\to$\,\emph{erd},
\emph{green}\,$\to$\,\emph{ereng}, \emph{blue}\,$\to$\,\emph{uleb},
\emph{yellow}\,$\to$\,\emph{leloyw}, \emph{tomato}\,$\to$\,\emph{aomtto},
\emph{frog}\,$\to$\,\emph{orgf}, \emph{sky}\,$\to$\,\emph{ksy},
\emph{lemon}\,$\to$\,\emph{oemnl}, \emph{jail}\,$\to$\,\emph{ialj},
\emph{keg}\,$\to$\,\emph{ekg}, \emph{palace}\,$\to$\,\emph{aalcpe},
\emph{table}\,$\to$\,\emph{labet}), rendered across all $320$ chips with the
identical font, size, color mapping, and prompt ($38{,}400$ trials/model).
Claude~3.7~Sonnet's shuffled-letter run was acquired in reasoning mode,
whereas Kimi-K2.6, Qwen3.6-27B, GPT-4o, and GPT-5.5 were acquired without
explicit reasoning.
\item \emph{Word-free pure-color baseline (\texttt{qtrbase}; Claude, Kimi, Qwen):}
each of the $320$ WCS chips was rendered as a centered solid colored square of
$29\times29$ pixels ($841$ non-black pixels, bounding box $[98,98,126,126]$ on
the $224\times224$ black canvas, approximately area-matched to the stroke area
of a centered $56$-px word) with no text, queried $10$ times per chip
($3{,}200$ trials/model) with a matched square-color identification prompt
(``identify the color of the square,'' JSON output over the eleven BCTs).
\item \emph{Independent color-match rating (all five models):} all five models
rated each primary-set chromatic word against every Munsell chip from $0$ to
$100$ according to how well the displayed square color patch matches the word's
conceptual color dimension (temperature $1.0$, $10$ repetitions/pair;
Claude~3.7~Sonnet, Kimi-K2.6, and Qwen3.6-27B also rated the expansion-set
words, totaling $172{,}800$ rating trials across the five models). The verbatim
rating prompt is reproduced below.
\item \emph{Explicit reasoning and token log-probabilities:} Claude~3.7~Sonnet
was evaluated in paired reasoning and no-reasoning modes across all $320$
primary-set chips ($38{,}400$ trials/mode). Kimi-K2.6 and Qwen3.6-27B were
evaluated in matched reasoning (explicit thinking enabled) and no-reasoning
modes on a fixed hue- and lightness-stratified $40$-chip subset
(\path{munsell_hue_lightness_40_v1}: $5$ chips per lightness level across
all $8$ levels, covering all $40$ unique hues, seed $20271028$; $4{,}800$
trials/mode/model). Top-$20$ token log-probabilities on the primary set were
collected for GPT-4o (via API \texttt{logprobs} flags) and Qwen3.6-27B (via
local vLLM serving of \path{Qwen/Qwen3.6-27B} with thinking disabled,
temperature $1.0$, top-$p$ $1.0$, \path{top_logprobs=20}); Claude, GPT-5.5,
and Kimi were excluded from log-probability analyses due to API or local
serving constraints.
\end{enumerate}

\begin{lstlisting}[style=prompt]
[system]
You are an intelligent assistant capable of processing both visual and textual information.

Your task is to evaluate the correspondence between a linguistic concept and a visual color stimulus. Use your general world knowledge and common sense to determine how well a specific color represents a given concept.

Note on the Image: The provided image contains a square color patch centered on a black background. Please ignore the black background and focus solely on the color of the central square.

[user]
Please evaluate the match between the following concept and the color shown in the image.

Concept: "{word}"
Image: [Color patch on black background]

Based on your knowledge of the world, rate how accurately the color in the image matches the color dimension of concept "{word}" on a scale from 0 to 100.

- 0: No association, or the color is completely wrong for this concept.
- 50: Plausible match, or this is atypical color of the concept.
- 100: Perfect match, or this is the typical color of the concept.

Output ONLY the integer score.
\end{lstlisting}

\begin{table*}[tp]
\centering
\small
\setlength{\tabcolsep}{4.5pt}
\begin{tabular}{@{}lccccccc@{}}
\toprule
Model & Primary Beta & Shuffled & Expansion & Color-match & Word-free & Paired & Top-20 \\
      & (12w $\times$ 320) & (12w $\times$ 320) & (62w $\times$ 320) & rating & (\texttt{qtrbase}) & reasoning & logprobs \\
\midrule
Claude 3.7 Sonnet & \checkmark & \checkmark$^{\ast}$ & \checkmark & \checkmark\ (Full) & \checkmark & \checkmark\ (320 chips) & --- \\
Kimi-K2.6         & \checkmark & \checkmark & \checkmark & \checkmark\ (Full) & \checkmark & \checkmark\ (40 chips)  & --- \\
Qwen3.6-27B       & \checkmark & \checkmark & \checkmark & \checkmark\ (Full) & \checkmark & \checkmark\ (40 chips)  & \checkmark\ (vLLM) \\
GPT-4o (2024-11-20) & \checkmark & \checkmark & --- & \checkmark\ (Primary) & --- & --- & \checkmark\ (API) \\
GPT-5.5           & \checkmark & \checkmark & --- & \checkmark\ (Primary) & --- & --- & --- \\
\bottomrule
\end{tabular}
\caption{Model-by-experiment coverage matrix across all five evaluated MLLMs.
Text-only 2AFC vocabulary validation (anchor and axis) was conducted on
Claude~3.7~Sonnet, Kimi-K2.6, and Qwen3.6-27B. $^{\ast}$Claude's
shuffled-letter run was acquired in reasoning mode; all other shuffled-letter
runs were acquired without explicit reasoning.}
\label{tab:coverage-matrix}
\end{table*}

\noindent\textbf{Model access, providers, and collection environment.} We did
not train or fine-tune any model. All remote queries were executed from a
single local workstation (Windows~11) with a lightweight Python client
(\texttt{requests}), with concurrency bounded by the number of API-key files
present (one worker per key). Every remote query---Stroop naming, shuffled
control, pure-color baseline, and color-match rating alike---used an
OpenAI-compatible HTTPS \path{/v1/chat/completions} \texttt{POST} request with
a Bearer key, carrying \texttt{model}, system/user \texttt{messages}, and
sampling fields (\texttt{temperature}, \texttt{top\_p}, \texttt{seed},
\texttt{presence\_penalty}, \texttt{frequency\_penalty}, and where set
\texttt{max\_tokens}), sending visual stimuli inline as base64
\texttt{image\_url} data-URIs and reading answers from
\path{choices[0].message.content} (with vendor \texttt{logprobs} flags appended
for GPT-4o). \emph{OpenRouter} and an OpenAI-compatible commercial API router
served Claude~3.7~Sonnet (\path{anthropic/claude-3.7-sonnet}), GPT-4o
(\path{openai/gpt-4o-2024-11-20}), and GPT-5.5 (\path{openai/gpt-5.5});
\emph{SiliconFlow} and \emph{Aliyun MaaS} served Kimi-K2.6
(\path{Pro/moonshotai/Kimi-K2.6}) and Qwen3.6-27B (\path{Qwen/Qwen3.6-27B});
and a local vLLM deployment of the identical \path{Qwen/Qwen3.6-27B} weights
provided top-$20$ token log-probabilities. Table~\ref{tab:coverage-matrix}
summarizes model-by-experiment coverage across the study.

\section{Surface Fitting}
\label{sec:surface}

This section expands the two-stage surface construction summarized by
Algorithm~\ref{alg:surface} of the main text: a per-channel Gaussian-process classifier
(Stage~1) followed by a per-cell Dirichlet reconstruction (Stage~2).

\noindent\textbf{Gaussian-process classification (Stage~1).} Per word and BCT
channel $c\in C$ ($|C|=11$), we fit a one-vs-rest (OvR) sparse variational GP
classifier (SVGP) on the binary outcome $\mathbf{1}\{r_i{=}c\}$
\citep{rasmussenGaussianProcessesMachine2006,
hensmanScalableVariationalGaussian2015}, using $M{=}100$ $K$-means inducing
points, a Bernoulli likelihood, and L-BFGS-B optimization of the evidence lower
bound. Each chip's coordinates are encoded as
$x_i=[\cos(2\pi h_i/40),\,\sin(2\pi h_i/40),\,z(l_i)]$, where the cyclic
$(\cos,\sin)$ hue embedding lets a standard isotropic RBF kernel wrap smoothly
around the hue circle and $z(l_i)$ is z-scored Munsell lightness (mean $0$,
SD $1$ over the measured levels $l\in\{2,\dots,9\}$). We evaluate each fitted
latent posterior $(\mu_c,\sigma_c)$ on an interpolated $40\times100$
($4000$-cell) lightness-by-hue grid for visualization and surface summaries.

\noindent\textbf{Joint distribution via Dirichlet moment-matching (Stage~2).}
Because the eleven OvR classifiers are fit independently, their marginal
probabilities need not sum to one and a naive normalization would discard
channel uncertainty. At each grid cell $g$, we instead draw $S{=}2000$
independent latent samples $f_c^{(s)}\sim\mathcal{N}(\mu_c(g),\sigma_c(g)^2)$,
map them through the sigmoid $p_c^{(s)}=\sigma(f_c^{(s)})$, normalize across
the eleven channels $p^{(s)}\leftarrow p^{(s)}/\sum_{c}p_c^{(s)}$, and compute
per-channel means $m_c$ and variances $v_c$. We summarize these samples by a
single shared concentration
$\alpha_0=\mathrm{clip}(\operatorname{median}_c[m_c(1-m_c)/v_c-1],\,10^{-3},\,10^{6})$
and report Dirichlet parameters $\alpha(g)=\alpha_0\,m$
\citep{minkaEstimatingDirichletDistribution2000}. Clipping $\alpha_0$ to
$[10^{-3},10^{6}]$ prevents degenerate non-positive concentrations in noisy
cells and numerical overflow in near-deterministic cells where $v_c\to0$.
Because Stage~1 fits eleven independent marginal Bernoulli GPs and Stage~2
retains per-cell marginal moments rather than spatial cross-cell covariances,
the resulting Dirichlet field is an uncertainty-aware per-cell approximation
rather than a joint spatially correlated multiclass GP. Accordingly, all formal
inferential tests operate on genuinely independent units (repeated trials,
words, or models) or autocorrelation-preserving permutation nulls, and raw
$320$-cell empirical counts are retained for reconstruction-free controls and
robustness checks (Appendix~\ref{sec:validation}--\ref{sec:crossmodel}).

\noindent\textbf{Association-rating surfaces.} The color-match rating gives,
per word, a $0$--$100$ scalar rating at every chip rather than a categorical
choice. We smooth these ratings into a per-word \emph{association surface} with
the same GP machinery, changing only the likelihood to a \emph{Gaussian}
(identity link) on $(h,l)\to\text{rating}$ with cyclic hue encoding, z-scored
lightness, RBF kernel, $M{=}100$ inducing points, and learned observation
noise. Because the outcome is scalar, no OvR split or Dirichlet reconstruction
is needed. Multi-start optimization retains the lowest-loss solution,
preventing zero-inflated rating maps from collapsing onto flat surfaces.

\section{Surface Validation and Reconstruction Robustness}
\label{sec:validation}

Four complementary checks validate using the GPC posterior surfaces and verify
that our substantive conclusions do not depend on smoothing or reconstruction
hyperparameters.

\begin{figure*}[tp]
\centering
\includegraphics[width=0.86\textwidth]{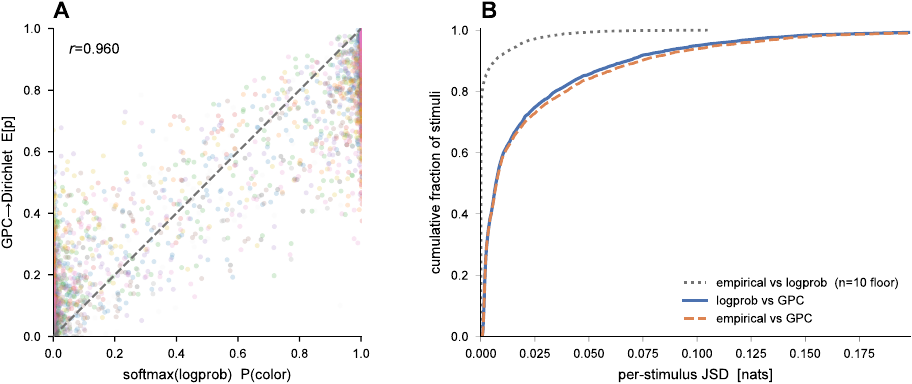}
\caption{Log-probability validation of the GPC answer distribution (GPT-4o;
mean BCT coverage $0.9985$). (A)~Per-cell agreement between the softmax of
withheld top-$20$ log-probabilities and the GPC$\rightarrow$Dirichlet posterior
mean across (stimulus, BCT channel) cells against the identity line
(active-cell Pearson $r=0.960$). (B)~ECDF of per-stimulus Jensen--Shannon
divergence: logprob-vs-GPC closely tracks empirical-vs-GPC right beside the
ten-draw sampling floor.}
\label{fig:logprob}
\end{figure*}

\noindent\textbf{Out-of-sample cross-validation.} On the primary words, three
held-out schemes (five-fold within cell, leave-one-lightness, and
interleaved-hue) yielded multiclass log-loss $\approx4$--$5\times$ lower than
raw per-cell frequencies, remained mean-calibrated on active channels
(expected calibration error $<0.025$), and accurately predicted held-out
lightness and hue structure (Pearson $r\approx0.88$--$0.94$).

\noindent\textbf{Log-probability cross-check.} For GPT-4o (mean eleven-BCT
top-$20$ probability coverage $0.9985$), the softmax of withheld token
log-probabilities matched the GPC$\to$Dirichlet posterior cell by cell
(Pearson $r=0.960$; identical top-$1$ color $97.9\%$; pooled eleven-BCT
marginal JSD $10^{-5}$; Fig.~\ref{fig:logprob}). Because the GPC surface is fit
exclusively on hard $0/1$ sampled labels and never accesses the
log-probabilities, this provides an independent check rather than a tautology;
the per-stimulus residual (median $0.007$ nats, at the ten-draw sampling floor)
reflects the fit's deliberate cross-stimulus smoothing. This agreement
establishes that the GPC posterior faithfully recovers the underlying response
distribution.

\begin{figure*}[tp]
\centering
\includegraphics[width=0.84\textwidth]{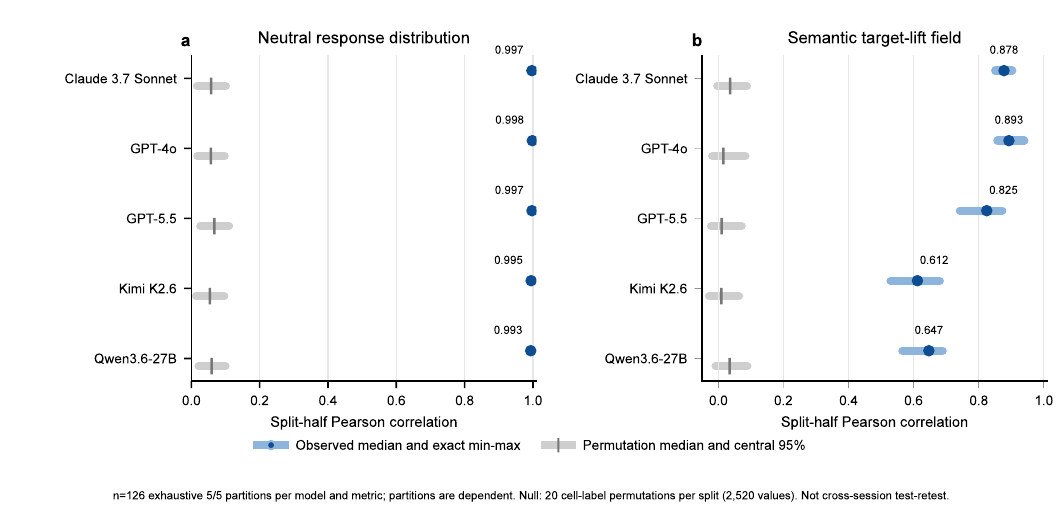}
\caption{Exhaustive $5/5$ split-half reliability ($n=126$ partitions per model)
against cell-label permutation nulls ($20$ permutations per split) for (a)~the
raw neutral response distribution and (b)~the raw semantic target-lift field
across all five models.}
\label{fig:reliability}
\end{figure*}

\phantomsection\label{app:reliability}
\noindent\textbf{Neutral-baseline split-half reliability across five models.}
Because the distance metric $d$ and all congruent lifts reference the
neutral-word baseline, we evaluated repeated-trial stability across all
$\binom{10}{5}/2 = 126$ exhaustive $5/5$ partitions of the ten neutral-word
repetitions per chip in all five primary models (Table~\ref{tab:reliability}
and Fig.~\ref{fig:reliability}). Raw neutral response distributions achieved
median split-half Pearson $r=0.993$--$0.998$ (exact minimum across all $126$
partitions $\ge0.992$; Spearman--Brown corrected $0.997$--$0.999$), far above
the cell-label permutation null ($20$ permutations per split, $2{,}520$ null
values, all $p<0.001$). Split-half reliability of the raw semantic target-lift
field was likewise well above chance ($r=0.612$--$0.893$, all $p<0.001$). We
note explicitly that these partitions measure within-campaign repeated-trial
stability (and the $126$ partitions are dependent), rather than cross-session
test--retest reliability across distinct dates or API deployments.

\begin{table}[tb]
\centering
\small
\setlength{\tabcolsep}{3.5pt}
\begin{tabular}{@{}lcccc@{}}
\toprule
Model & Neutral $r$ & Neutral & Null & Lift $r$ \\
      & median [min, max] & SB & med. & median \\
\midrule
Claude 3.7 & .997 [.996, .998] & .998 & .058 & .878 \\
GPT-4o     & .998 [.997, .999] & .999 & .057 & .893 \\
GPT-5.5    & .997 [.996, .998] & .998 & .067 & .825 \\
Kimi-K2.6  & .995 [.993, .996] & .997 & .054 & .612 \\
Qwen3.6    & .993 [.992, .995] & .997 & .060 & .647 \\
\bottomrule
\end{tabular}
\caption{Exhaustive $5/5$ split-half reliability ($126$ unique partitions per
model) of raw neutral-baseline distributions and semantic target-lift fields.
SB: Spearman--Brown median; Null med.: median over $2{,}520$ cell-label
permutations (all observed medians $p<0.001$). Measures repeated-trial
stability, not cross-session test--retest.}
\label{tab:reliability}
\end{table}

\begin{table*}[t]
\centering
\small
\setlength{\tabcolsep}{4pt}
\begin{tabular}{@{}lcccccc@{}}
\toprule
GPC Variant & Med.\ $r$ & Med.\ JSD & Top-1 & Union Proto.\ [95\% CI] & Union Assoc.\ [95\% CI] & Grand Peak ($d$) \\
\midrule
Canonical ($M{=}100$, $40{\times}100$) & 1.000 & .0000 & 1.000 & .153 [.112, .194] & .048 [.012, .084] & .092 (2.25) \\
Init seed 17             & .996 & .0064 & .985 & .125 [.081, .169] & .054 [.019, .089] & .084 (2.25) \\
Init seed 42             & .997 & .0052 & .987 & .149 [.110, .188] & .033 [-.001, .068] & .088 (2.25) \\
Init seed 2027           & .996 & .0072 & .985 & .137 [.095, .180] & .045 [.009, .080] & .093 (2.25) \\
Inducing $M{=}50$        & .997 & .0046 & .986 & .147 [.104, .190] & .042 [.009, .075] & .088 (1.75) \\
Inducing $M{=}150$       & .997 & .0055 & .988 & .144 [.103, .186] & .051 [.012, .089] & .091 (2.25) \\
MaxIter $=100$           & .998 & .0032 & .985 & .146 [.106, .186] & .048 [.013, .082] & .089 (2.25) \\
MaxIter $=400$           & .999 & .0020 & .990 & .157 [.115, .198] & .049 [.012, .087] & .094 (2.25) \\
Grid $50{\times}20$      & .999 & .0017 & .993 & .154 [.112, .195] & .048 [.011, .084] & .096 (2.25) \\
Grid $150{\times}60$     & 1.000 & .0001 & .999 & .153 [.111, .195] & .049 [.013, .085] & .093 (2.25) \\
Reduced fit              & .994 & .0094 & .978 & .138 [.098, .178] & .041 [.008, .074] & .090 (2.25) \\
Expanded fit             & .996 & .0068 & .984 & .148 [.106, .190] & .050 [.010, .090] & .094 (2.25) \\
\bottomrule
\end{tabular}
\caption{Reconstruction sensitivity across $12$ GPC hyperparameter
configurations ($246$ model$\times$task$\times$word surfaces per variant).
Surface fidelity metrics compare each non-canonical variant against the
canonical baseline; union-ROI lifts summarize the five-model primary set ($20$
prototype and $20$ associated units); Grand Peak reports the three-model
$62$-word expansion locality peak lift and peak distance $d$.}
\label{tab:gpc-robustness}
\end{table*}

\begin{figure*}[t]
\centering
\includegraphics[width=0.84\textwidth]{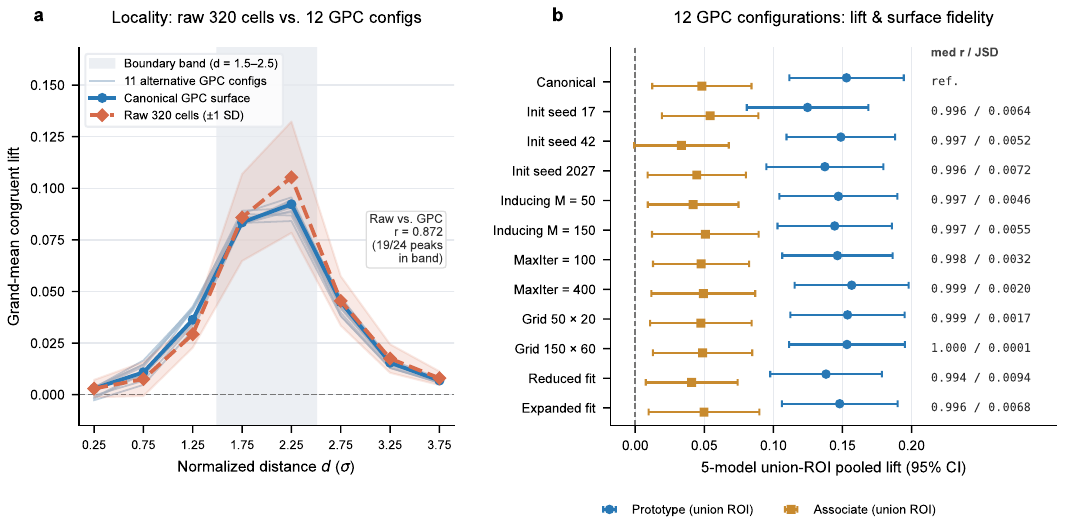}
\caption{Reconstruction robustness of spatial locality and pooled semantic
lift. (a)~Grand-mean congruent lift on the $62$-word expansion set ($3$ models)
comparing raw $320$-cell empirical proportions without smoothing (dashed
orange, $\pm 1$ SD band) against the canonical GPC surface (solid blue) and all
$11$ alternative GPC configurations (thin blue curves); shaded region marks the
prespecified $d=1.5$--$2.5$ boundary band. (b)~Five-model union-ROI pooled
prototype and associate lifts ($95\%$ between-unit CIs) across all $12$ GPC
configurations alongside median surface Pearson $r$ and median JSD against
canonical.}
\label{fig:reconstruction-robustness}
\end{figure*}

\noindent\textbf{Reconstruction-free $320$-cell locality check.} To verify that
boundary-peaked locality is not an artifact of GP smoothing or dense-grid
interpolation, we recomputed intrinsic-tuning centroids, spreads, normalized
distances $d$, and binned congruent lifts directly from empirical response
proportions on the $320$ measured WCS chips (with cellwise Jeffreys
$\mathrm{Dirichlet}(0.5)$ uncertainty intervals and zero spatial smoothing) on
the $62$-word expansion set across Claude, Kimi, and Qwen. The raw $320$-cell
grand-mean lift reproduced the exact same boundary-peaked decay: peaking at
$d=2.25$ ($+0.1053$, max between-model SD $0.0270$) and falling to $+0.0080$ at
$d=3.75$, with $19/24$ individual model$\times$color curves peaking inside the
prespecified $d\in[1.5,2.5]$ boundary band and near-field congruent shares of
$0.850$ (Claude), $0.919$ (Kimi), and $0.644$ (Qwen). Across all $174$
model$\times$group$\times$bin points, raw empirical profiles correlated strongly
with canonical GPC profiles at Pearson $r=0.872$ (Claude $0.897$, Kimi $0.935$,
Qwen $0.807$; Fig.~\ref{fig:reconstruction-robustness}a).

\noindent\textbf{Sensitivity across $12$ GPC reconstruction configurations.} We
conducted a full refit campaign across $12$ prespecified GPC configurations
varying initialization seed (\texttt{seed 17/42/2027}), inducing-point count
($M\in\{50,150\}$), L-BFGS-B iterations ($\mathrm{maxiter}\in\{100,400\}$),
evaluation grid resolution ($50\times20$ and $150\times60$), and combined
reduced/expanded budgets ($246$ model$\times$task$\times$word surfaces per
configuration; Table~\ref{tab:gpc-robustness} and
Fig.~\ref{fig:reconstruction-robustness}b). All non-canonical surfaces were
linearly interpolated onto the canonical $40\times100$ grid for comparison.
Across all $11$ non-canonical variants, reconstructed surfaces were nearly
identical to canonical (median joint Pearson $r\in[0.994, 1.000]$, median
$\mathrm{JSD}\in[0.00006, 0.00936] < 0.010$, median top-$1$ agreement
$97.8\%$--$99.9\%$). Every substantive headline conclusion held across all $12$
configurations: (i)~five-model prototype union-ROI lifts remained strictly
positive ($0.125$--$0.157$, all 95\% CIs $>0$), (ii)~expansion grand-mean
locality peaked inside $d\in[1.75,2.25]$ in $12/12$ configurations (grand
profile $r=0.992$--$1.000$, $21$--$24$ of $24$ individual profiles peaking in
band), and (iii)~all $24/24$ word-level rating--distance correlations remained
negative in every configuration (word-$\rho$ MAE $\le0.006$). At finer
granularity, associated-word point estimates remained positive across all $12$
configurations, but under one random initialization
(\texttt{initialization\_seed\_42}) the between-unit $95\%$ CI narrowly crossed
zero (union $[-0.001, 0.068]$, whole-grid $[-0.001, 0.009]$, LOMO
$[-0.003, 0.063]$), and two initialization seeds lowered the $5$th-percentile
tail of individual model--color locality correlations.

\section{Cross-Model Effect Size, Strict Non-Color Subsets, and Shuffled-Letter Control}
\label{sec:crossmodel}

This section details the five-model primary analyses summarized in Figs.~2--3
of the main text, together with three targeted robustness checks: the strict
$40$-word non-color expansion subset, reconstruction-free raw-$320$-chip pooled
permutation tests, and the five-model shuffled-letter control.

For a word $w$ with congruent BCT channel $c(w)$, the effect field is the
posterior-mean difference from the neutral baseline,
$\mathrm{md}(l,h)=\mathbb{E}[P(c(w)\mid w,l,h)]-\mathbb{E}[P(c(w)\mid
\mathrm{neutral},l,h)]$, taken as the analytic mean of the per-cell joint
Dirichlet; the neutral baseline averages the collection's neutral words.

\noindent\textbf{Effect size and pooled confidence interval.} Each (model,
word) pair contributes one scalar, the mean of $\mathrm{md}$ over a shared
union ROI: the cells where at least one model satisfies
$|\mathrm{md}|\ge\tau$ ($\tau=0.10$), held identical across models. Its error
bar in main text Fig.~\ref{fig:forest} is the ROI-mean per-cell posterior SD from the analytic
Beta marginal of the joint Dirichlet
($\mathrm{Var}(P_k)=a(s-a)/[s^2(s+1)]$ with $a=\alpha_k$, $s=\sum\alpha$),
with the four-neutral-word baseline contributing $\tfrac{1}{4}$ of its mean
per-word variance. The pooled summary per word type is an equal-weight mean
over the $20=4\text{ colors}\times5\text{ models}$ units, with a $95\%$
between-unit interval $\mathrm{mean}\pm1.96\cdot\mathrm{SD}/\sqrt{20}$
(deliberately preserving cross-model and cross-color heterogeneity rather than
using an inverse-variance fixed-effect pool). The pooled prototype lift was
$0.152$ ($95\%$ CI $[0.109,0.196]$) and the pooled associate lift $0.045$
($[0.010,0.080]$).

\noindent\textbf{Robustness of the prototype advantage.} The
prototype-to-associate ratio was invariant to ROI choice: $3.38$ under the
union ROI, $3.39$ on the whole grid with no selection (pooled prototype
$0.026$, associate $0.008$), and $4.02$ under a leave-one-model-out (LOMO) ROI.
Re-scoring each model on cells selected solely by the other four models yielded
a pooled prototype lift of $0.156$ (slightly above the union ROI's $0.152$),
confirming that ROI self-selection did not inflate the effect.

\noindent\textbf{Cross-model spatial consistency and prototype contrast.} For
each word we z-scored every model's $4000$-cell $\mathrm{md}$ field and took
the mean pairwise Pearson correlation over the $\binom{5}{2}=10$ model pairs
(whole-field, no ROI selection). Mean agreement was $0.464$ for prototypes
(\emph{red} $0.267$, \emph{green} $0.455$, \emph{blue} $0.505$, \emph{yellow}
$0.628$) and $0.098$ for associates. Under a $2$D toroidal roll-null
($P=2000$ draws; empirical floor $p\approx0.0005$), both groups far exceeded
chance (prototype $z=22.3$, associate $z=5.9$); under a stricter hue-only roll
null preserving lightness alignment, $z=18.1$ (prototype) and $z=4.8$
(associate), the values quoted in the main text. With the word as inferential
unit, the observed contrast $\bar r_{\text{proto}}-\bar r_{\text{assoc}}=0.366$
achieved perfect rank separation across all $\binom{8}{4}=70$ exact word-label
permutations (one-sided $p=0.014$), stayed positive dropping any model
(LOMO $D\in[0.293,0.438]$), and beat the roll-null on $D$ ($p\approx0.0005$).

\begin{table*}[tp]
\centering
\small
\setlength{\tabcolsep}{5pt}
\begin{tabular}{@{}llcccc@{}}
\toprule
Subset & Model & Union ROI [95\% CI] & LOMO ROI [95\% CI] & Whole Grid [95\% CI] & Positive units \\
\midrule
All 48    & Pooled (3 models) & .0822 [.0678, .0966] & .0718 [.0575, .0860] & .0121 [.0095, .0148] & 120/144 (83.3\%) \\
\midrule
Strict 40 & Claude 3.7 Sonnet & .0557 [.0297, .0817] & .0431 [.0205, .0675] & .0071 [.0043, .0102] & 30/40 (75.0\%) \\
Strict 40 & Kimi-K2.6         & .0934 [.0743, .1123] & .0795 [.0616, .0983] & .0134 [.0102, .0168] & 37/40 (92.5\%) \\
Strict 40 & Qwen3.6-27B       & .0773 [.0585, .0951] & .0668 [.0510, .0821] & .0095 [.0064, .0124] & 33/40 (82.5\%) \\
Strict 40 & Pooled (3 models) & .0755 [.0610, .0897] & .0631 [.0495, .0769] & .0100 [.0077, .0124] & 100/120 (83.3\%) \\
\midrule
Excl.\ 8  & Pooled (3 models) & .1157 [.0879, .1435] & .1150 [.0830, .1470] & .0227 [.0158, .0296] & 20/24 (83.3\%) \\
\bottomrule
\end{tabular}
\caption{Associated-noun congruent lifts on the $62$-word expansion set ($3$
models) before and after excluding all $8$ potential lexical color terms
(\emph{violet, lilac, cobalt, jade, blush, orchid, plum, tomato}). Intervals
are $95\%$ CIs from $20{,}000$ word-cluster bootstraps stratified by target
color. On the strict $40$-word subset, $100/120$ model--word pairs and $36/40$
($90.0\%$) word means across models are positive.}
\label{tab:strict-noncolor}
\end{table*}

\begin{figure*}[p]
\centering
\includegraphics[width=0.86\textwidth,height=0.78\textheight,keepaspectratio]{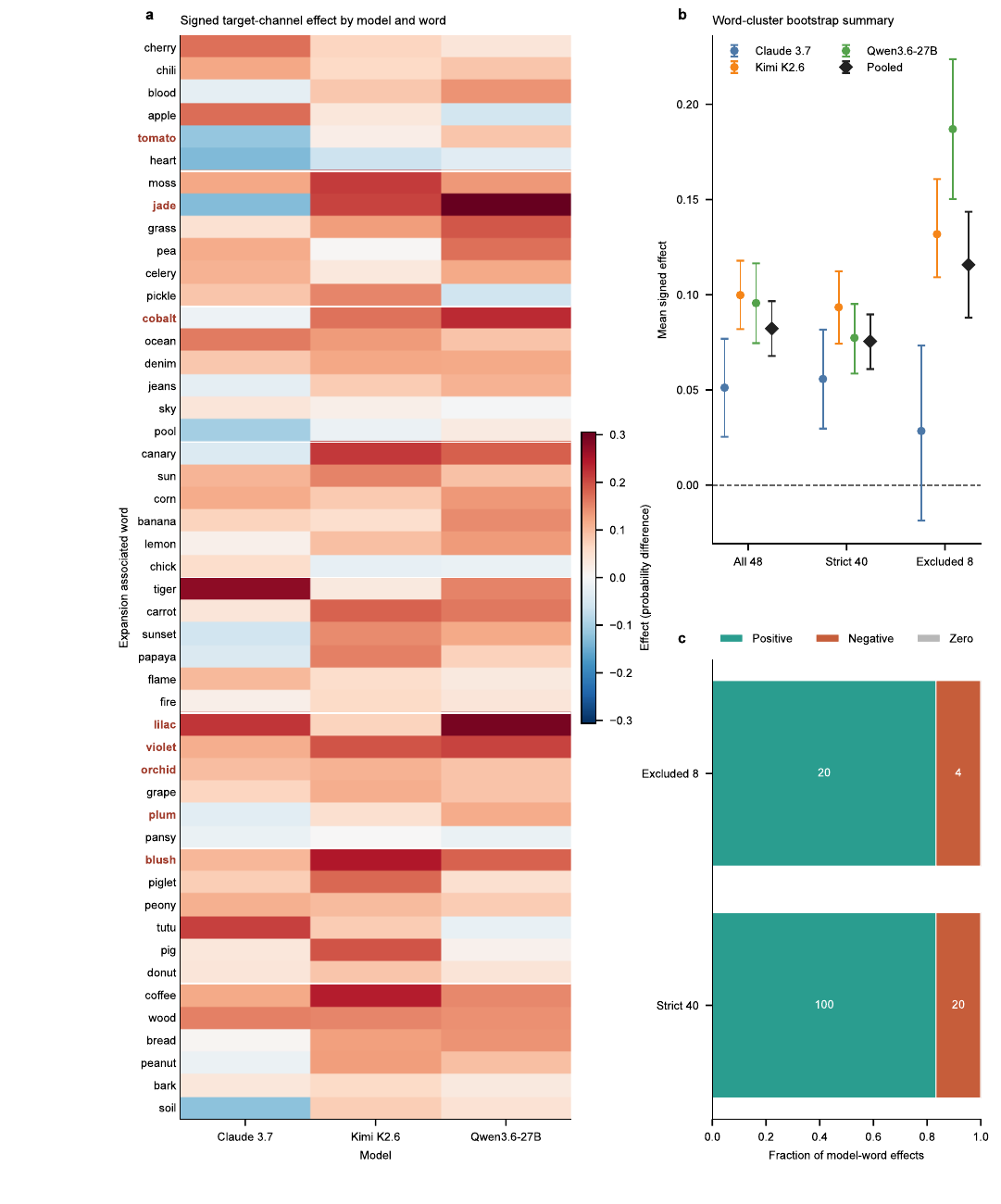}
\caption{Expansion associated-noun effects after excluding all eight potential
lexical color terms (highlighted in dark red on the $y$-axis). (a)~Signed
target-channel union-ROI effect per model and word across all $48$ associated
nouns. (b)~Target-color-stratified word-cluster bootstrap means and $95\%$ CIs
for all $48$, strict $40$, and excluded $8$ nouns. (c)~Positive vs.\ negative
model--word effect fractions ($100/120$ positive in the strict $40$-word
subset).}
\label{fig:strict-effect}
\end{figure*}

\phantomsection\label{app:strict40}
\noindent\textbf{Expansion replication and strict non-color associated-noun
subset.} Because eight nouns in the $62$-word expansion set can also serve as
lexical color names in English (\emph{violet}, \emph{lilac}, \emph{cobalt},
\emph{jade}, \emph{blush}, \emph{orchid}, \emph{plum}, \emph{tomato}), we
re-evaluated the associated-noun effect after removing all eight words, leaving
$40$ strictly non-color concrete nouns ($120$ model--word pairs across Claude,
Kimi, and Qwen; Table~\ref{tab:strict-noncolor} and
Fig.~\ref{fig:strict-effect}). Positive congruent lifts persisted robustly in
every model and under every ROI scheme: union-ROI pooled mean $0.0755$
($95\%$ word-stratified bootstrap CI $[0.0610, 0.0897]$, $20{,}000$ draws),
LOMO-ROI $0.0631$ $[0.0495, 0.0769]$, and whole-grid $0.0100$
$[0.0077, 0.0124]$. Directionally, $100/120$ ($83.3\%$) model--word pairs and
$36/40$ ($90.0\%$) word means across models were positive ($25/40$ positive in
all three models, $14/40$ mixed, $1/40$ negative in all three).

\phantomsection\label{app:rawperm}
\noindent\textbf{Reconstruction-free $320$-chip pooled permutation tests.} To
test the pooled five-model primary lifts directly on the $320$ observed WCS
chips without GPC smoothing or fixed-ROI circularity, we ran $P=999$
within-chip trial permutations relabeling the $50$ categorical responses ($10$
target + $40$ neutral) within each chip and rebuilding the union and LOMO ROIs
($|\text{raw lift}|\ge0.10$) inside every permutation
(Table~\ref{tab:raw-perm}). Both prototype and associated-noun pooled lifts
far exceeded the null under all three spatial schemes (all one-sided
$p=0.001$, the empirical floor at $P=999$).

\begin{table}[tb]
\centering
\small
\setlength{\tabcolsep}{3.5pt}
\begin{tabular}{@{}llcccc@{}}
\toprule
Scheme & Word group & Obs.\ lift & Null mean & Null $q_{95}$ & $p$ \\
\midrule
Union ROI  & Prototype  & .1444 & .0026 & .0106 & .001 \\
Union ROI  & Associated & .0479 & .0015 & .0084 & .001 \\
LOMO ROI   & Prototype  & .1468 & .0004 & .0087 & .001 \\
LOMO ROI   & Associated & .0420 & -.0003 & .0065 & .001 \\
Whole grid & Prototype  & .0261 & .0000 & .0009 & .001 \\
Whole grid & Associated & .0068 & .0000 & .0005 & .001 \\
\bottomrule
\end{tabular}
\caption{Reconstruction-free pooled permutation tests ($P=999$, within-chip
relabeling of $50$ responses per chip across all five models on the $320$
observed WCS chips). Union and LOMO ROIs ($|\text{raw lift}|\ge0.10$) are
rebuilt inside every permutation.}
\label{tab:raw-perm}
\end{table}

\begin{table*}[tp]
\centering
\small
\setlength{\tabcolsep}{4.5pt}
\begin{tabular}{@{}lcccccc@{}}
\toprule
Model & Signed Beta & Signed Shuffle & $|\text{Beta}|$ & $|\text{Shuffle}|$ &
$|\text{Beta}|-|\text{Shuffle}|$ [95\% CI] & $P(\text{closer})$ \\
\midrule
Claude 3.7 Sonnet$^{\ast}$ & +.0194 & +.0038 & .0248 & .0115 & +.0133 [.0118, .0148] & 1.000 \\
Kimi-K2.6                  & +.0137 & +.0017 & .0137 & .0051 & +.0086 [.0066, .0102] & 1.000 \\
Qwen3.6-27B                & +.0231 & -.0015 & .0232 & .0061 & +.0171 [.0151, .0192] & 1.000 \\
GPT-4o                     & +.0129 & +.0025 & .0133 & .0064 & +.0069 [.0059, .0080] & 1.000 \\
GPT-5.5                    & +.0130 & +.0037 & .0130 & .0084 & +.0047 [.0033, .0058] & 1.000 \\
\midrule
Pooled: all 8 words (40 units) & +.0164 & +.0021 & .0176 & .0075 & +.0101 [.0094, .0108] & 1.000 \\
Pooled: prototypes (20 units)  & +.0261 & +.0051 & .0261 & .0080 & +.0181 [.0170, .0191] & 1.000 \\
Pooled: associates (20 units)  & +.0068 & -.0010 & .0091 & .0070 & +.0021 [.0012, .0030] & 1.000 \\
\bottomrule
\end{tabular}
\caption{Five-model shuffled-letter semantic control on raw $320$-cell
congruent lifts ($8$ semantic words per model). Absolute reductions toward zero
average $|\text{Beta}|-|\text{Shuffle}|$ across words with $95\%$ CIs from
$5{,}000$ within-cell multinomial bootstraps; $P(\text{closer})$ is the
bootstrap fraction $>0$. $^{\ast}$Claude shuffled-letter run acquired in
reasoning mode.}
\label{tab:shuffle-control}
\end{table*}

\begin{figure*}[t]
\centering
\includegraphics[width=0.86\textwidth]{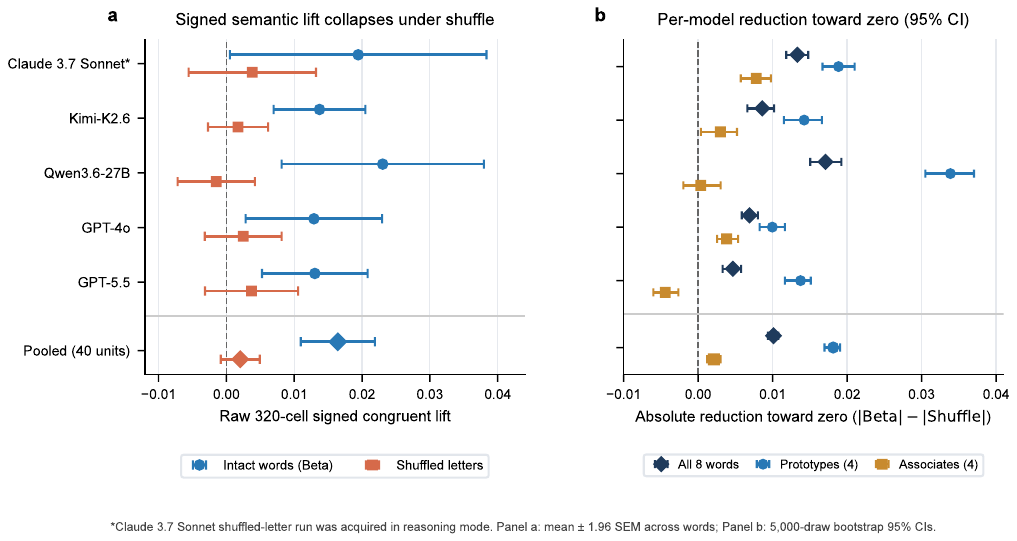}
\caption{Five-model shuffled-letter semantic control on raw $320$-cell
congruent lifts. (a)~Signed congruent lift collapses from intact primary words
(blue) to shuffled-letter strings (orange) in every model and across all $40$
pooled units ($+0.0164\,[0.0110,0.0219]\to+0.0021\,[-0.0008,0.0049]$).
(b)~Absolute effect reduction toward zero ($|\mathrm{Beta}|-|\mathrm{Shuffle}|$)
with $5{,}000$-draw within-cell multinomial bootstrap $95\%$ CIs for all eight
semantic words, prototypes, and associates.}
\label{fig:shuffle-control}
\end{figure*}

\phantomsection\label{app:shuffle}
\noindent\textbf{Five-model shuffled-letter semantic control.} To test whether
the observed congruent shifts stem from low-level pixel or character-shape
artifacts rather than intact lexical meaning, we evaluated the shuffled-letter
control across all five models on the raw $320$ WCS chips
(Table~\ref{tab:shuffle-control} and Fig.~\ref{fig:shuffle-control}). Across
all $40$ model--word units, the pooled signed raw-cell congruent lift collapsed
from $+0.0164$ (between-unit $95\%$ CI $[0.0110, 0.0219]$) for intact Beta
words to $+0.0021$ ($[-0.0008, 0.0049]$) for shuffled letters (prototypes
$+0.0261\to+0.0051$; associates $+0.0068\to-0.0010$). Measuring movement toward
zero via $|\mathrm{Beta}|-|\mathrm{Shuffle}|$ with $5{,}000$ within-cell
multinomial bootstraps (avoiding signed cancellation across words), every model
showed a reliable absolute reduction toward zero over the eight semantic words
and over prototypes ($5{,}000/5{,}000$ bootstrap draws positive in every
model). At the smaller associate-noun subgroup level, reductions were clearly
positive in Claude, Kimi, GPT-4o, and pooled ($+0.0021$ $[+0.0012, +0.0030]$),
whereas Qwen ($+0.0004$) and GPT-5.5 ($-0.0044$) exhibited small sign-reversed
shuffled shifts on individual words (notably \emph{ksy} for \emph{sky}). As
noted in Appendix~\ref{sec:stimuli-detail}, Claude's shuffled-letter run was
acquired in reasoning mode, whereas the other four models were acquired without
explicit reasoning.

\section{Per-Word Existence Test}
\label{sec:existence}

For every primary model we ran a per-word trial-level permutation test
\citep{nicholsNonparametricPermutationTests2002} on the congruent-channel
effect $\mathrm{md}(l,h)$, under two family-wise-error (FWER) criteria: a
\emph{max-cell} statistic (Westfall--Young: the largest $|\mathrm{md}|$ over
the $4000$ cells, significant when exceeding the $95$th percentile of
per-permutation null maxima) and a stricter \emph{cluster-mass} statistic (the
summed $|\mathrm{md}|$ of a supra-threshold cluster against the null of maximal
cluster masses). Both use $P=100$ trial relabelings preserving within-cell
exchangeability, so significance is assessed on independent repeated trials
rather than on the interpolated grid; the observed $\mathrm{md}$ is the same
$500$-draw posterior field used elsewhere. Cluster-mass deliberately penalizes
real but spatially focal effects (extent bias), so the two criteria can
disagree in either direction.

\begin{figure*}[t]
\centering
\includegraphics[width=0.88\textwidth]{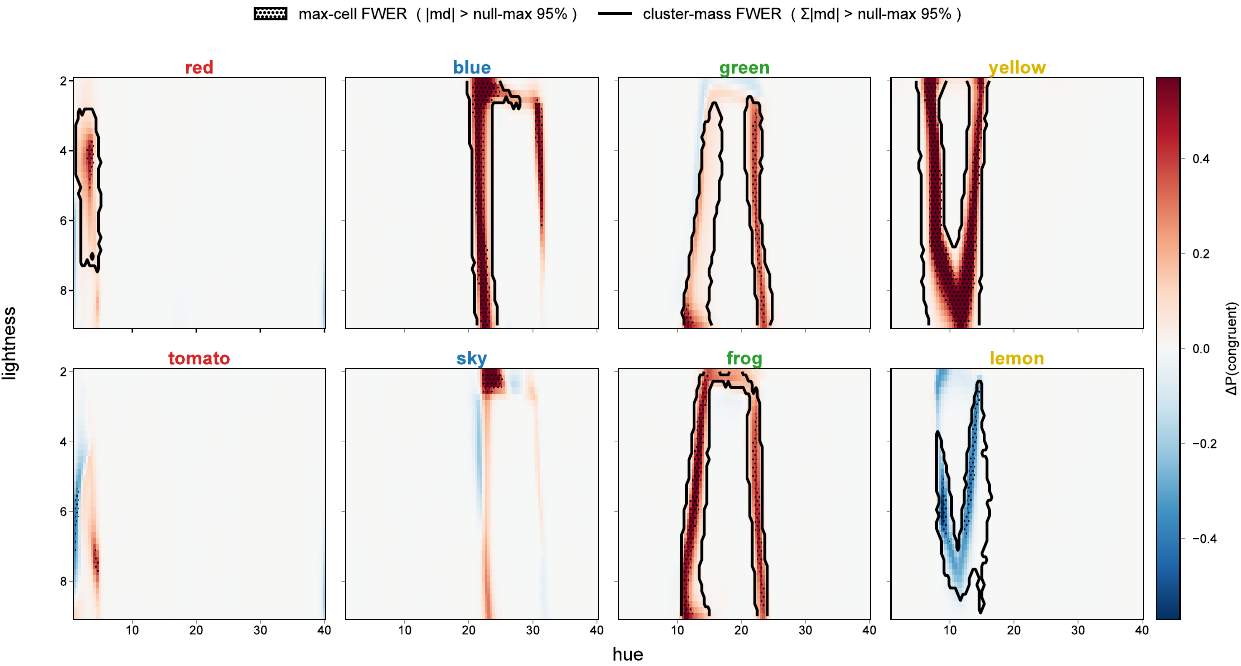}
\caption{Per-word congruent-channel effect maps for Claude~3.7~Sonnet (primary
set, English). Each panel shows $\mathrm{md}(l,h)$ on its congruent channel
over the Munsell grid (red: congruent lift; blue: suppression; shared scale).
Top row: prototypes (\emph{red/blue/green/yellow}); bottom row: associates
(\emph{tomato/sky/frog/lemon}). Overlays mark trial-level permutation FWER
significance ($P=100$): stippling, max-cell; black contour, cluster-mass.}
\label{fig:existence}
\end{figure*}

\noindent\textbf{Prototype words are robust across models.} Under max-cell FWER
the four prototypes are significant in $19/20$ model$\times$word cells, and
under cluster-mass in $18/20$; \emph{blue}, \emph{green}, and \emph{yellow}
clear both criteria in all five models. The single prototype miss is \emph{red}
in GPT-5.5 (max-cell $p=0.436$, peak $\mathrm{md}=+0.177$).

\begin{figure}[tb]
\centering
\includegraphics[width=\columnwidth]{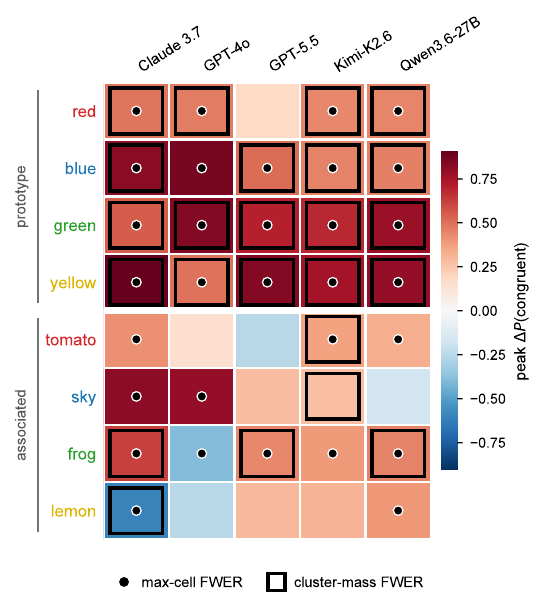}
\caption{Cross-model existence overview. Signed peak congruent-channel effect
(extreme cell by $|\mathrm{md}|$) for eight words $\times$ five models. Filled
dot: max-cell FWER significance; black cell border: cluster-mass FWER
significance ($P=100$, floor $0.0099$).}
\label{fig:existence-overview}
\end{figure}

\noindent\textbf{Associated words are weaker and heterogeneous.} Under
max-cell FWER the four associates are significant in $12/20$ cells, and under
cluster-mass in $6/20$. \emph{frog} is max-cell significant in all five models,
whereas \emph{tomato}, \emph{sky}, and \emph{lemon} reach max-cell significance
in two or three models each. Several focal associate shifts pass max-cell yet
fail cluster-mass (e.g., \emph{sky} in Claude~3.7 and GPT-4o, peak
$|\mathrm{md}|\approx0.8$), reflecting extent bias; conversely Kimi-K2.6's
\emph{sky} survives cluster-mass ($p=0.040$) but not max-cell ($p=0.168$), a
diffuse shift without a single extreme cell. Two associate extremes are
max-cell-significant congruent \emph{suppressions} (rendered blue in
Fig.~\ref{fig:existence-overview}), with distinct spatial signatures:
\emph{lemon} in Claude~3.7~Sonnet exhibits a broad suppression across color
space (peak $\mathrm{md}=-0.607$, raw whole-grid mean $-0.0188$), whereas
\emph{frog} in GPT-4o exhibits a localized negative peak ($\mathrm{md}=-0.396$)
while retaining a slightly positive raw whole-grid mean ($+0.0013$).

Figure~\ref{fig:existence} maps the Claude~3.7 per-word fields,
Figure~\ref{fig:existence-overview} summarizes signed peaks across all five
models, and Tables~\ref{tab:existence-maxcell}--\ref{tab:existence-mass} give
all per-word FWER $p$-values.

\begin{table}[tb]
\centering
\small
\setlength{\tabcolsep}{3.2pt}
\begin{tabular}{lccccc}
\toprule
Word & Claude 3.7 & GPT-4o & GPT-5.5 & Kimi-K2.6 & Qwen3.6 \\
\midrule
\multicolumn{6}{l}{\emph{Prototype}}\\
red    & \textbf{.020} & \textbf{.010} & .436          & \textbf{.010} & \textbf{.020} \\
blue   & \textbf{.010} & \textbf{.010} & \textbf{.010} & \textbf{.010} & \textbf{.010} \\
green  & \textbf{.010} & \textbf{.010} & \textbf{.010} & \textbf{.010} & \textbf{.010} \\
yellow & \textbf{.010} & \textbf{.010} & \textbf{.010} & \textbf{.010} & \textbf{.010} \\
\multicolumn{6}{l}{\emph{Associated}}\\
tomato & \textbf{.010} & .446          & .139          & \textbf{.020} & \textbf{.050} \\
sky    & \textbf{.010} & \textbf{.010} & .089          & .168          & .634 \\
frog   & \textbf{.010} & \textbf{.020} & \textbf{.010} & \textbf{.020} & \textbf{.010} \\
lemon  & \textbf{.010} & .257          & .089          & .168          & \textbf{.040} \\
\bottomrule
\end{tabular}
\caption{Max-cell FWER $p$-values per word and model ($P=100$ nulls; empirical
floor $0.010$). Bold: $p\le0.05$. \emph{lemon} (Claude~3.7) and \emph{frog}
(GPT-4o) are significant \emph{suppressions} (negative peak $\mathrm{md}$).}
\label{tab:existence-maxcell}
\end{table}

\begin{table}[tb]
\centering
\small
\setlength{\tabcolsep}{3.2pt}
\begin{tabular}{lccccc}
\toprule
Word & Claude 3.7 & GPT-4o & GPT-5.5 & Kimi-K2.6 & Qwen3.6 \\
\midrule
\multicolumn{6}{l}{\emph{Prototype}}\\
red    & \textbf{.020} & \textbf{.040} & .535          & \textbf{.010} & \textbf{.010} \\
blue   & \textbf{.020} & .069          & \textbf{.020} & \textbf{.010} & \textbf{.010} \\
green  & \textbf{.040} & \textbf{.010} & \textbf{.010} & \textbf{.010} & \textbf{.010} \\
yellow & \textbf{.010} & \textbf{.040} & \textbf{.010} & \textbf{.010} & \textbf{.010} \\
\multicolumn{6}{l}{\emph{Associated}}\\
tomato & .079          & .158          & .366          & \textbf{.030} & .079 \\
sky    & .119          & .059          & .119          & \textbf{.040} & .555 \\
frog   & \textbf{.010} & .129          & \textbf{.040} & .059          & \textbf{.050} \\
lemon  & \textbf{.030} & .149          & .089          & .198          & .109 \\
\bottomrule
\end{tabular}
\caption{Cluster-mass FWER $p$-values per word and model. Bold: $p\le0.05$. The
stricter criterion penalizes spatially focal effects, so several associate
words significant under max-cell (Table~\ref{tab:existence-maxcell}) do not
survive here.}
\label{tab:existence-mass}
\end{table}

\section{Hierarchical Locality, Uncertainty Control, and Trial-Level Mixture Diagnostics}
\label{sec:locality}

This section details the distance reformulation used in main text Fig.~\ref{fig:locality}
($62$-word expansion set on Claude~3.7~Sonnet, Kimi-K2.6, and Qwen3.6-27B),
followed by two controls testing competing accounts of the observed
modulation: word-free color-name uncertainty (\texttt{qtrbase}) and trial-level
token log-probability mixture diagnostics.

\noindent\textbf{Intrinsic-tuning cluster and normalized distance.} For each
model and congruent color $c$, the intrinsic-tuning cluster is the set of cells
whose neutral baseline exceeds a threshold,
$\mathrm{baseline\_}P(c)=\mathrm{mean}_{\text{neutral}}\,\mathbb{E}[P(c)]>0.05$.
Its center is the baseline-weighted centroid using a circular (Yamartino)
weighted mean over hue and a linear weighted mean over lightness, with weighted
spreads $\sigma_h,\sigma_l$. Each cell's normalized distance is the elliptical
$z$-radius
$d=\sqrt{(\mathrm{circdist}(h,h_0)/\sigma_h)^2+((l-l_0)/\sigma_l)^2}$, so
$d=1$ is the cluster's $1\sigma$ contour.

\noindent\textbf{Binning and the congruent share.} Distances are binned into
eight bins ($\mathrm{edges}=\mathrm{linspace}(0,4,9)$, centers
$0.25,\dots,3.75$; minimum $20$ cells per bin). Within each bin we report the
congruent lift and the \emph{congruent share},
$s=\sum[\mathrm{md}_c]^{+}/\max\!\left(\sum_{k=1}^{11}[\mathrm{md}_k]^{+},\,10^{-12}\right)$,
whose even-allocation reference is $1/11\approx0.091$. Flooring the total
positive enhancement denominator at $10^{-12}$ ensures well-defined behavior in
far-field bins where positive shifts approach zero (yielding $s=0$ whenever
$[\mathrm{md}_c]^{+}=0$). Both quantities are averaged over joint-Dirichlet
Monte-Carlo draws.

\begin{figure*}[tp]
\centering
\includegraphics[width=0.86\textwidth]{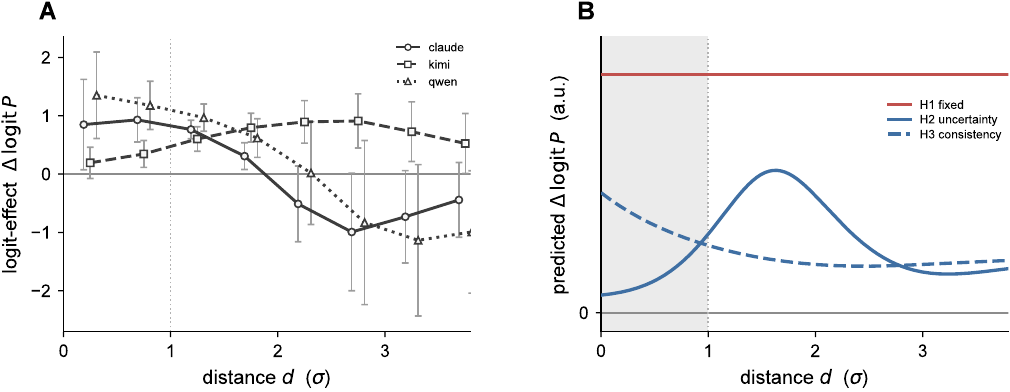}
\caption{Congruent-channel log-odds shift $\Delta L(d)$ versus
semantic--visual distance. (A)~Measured $\Delta L(d)$ per model (mean over
eight congruent groups; whiskers: $95\%$ CIs; dotted line: $d=1$). All three
models are strongly positive with tight intervals in the near field and change
with distance. (B)~Predictions of H1 (distance-invariant weight, flat at
$\beta$), H2 (boundary-peaked uncertainty weight), and H3 (core-max
monotonically decreasing consistency weight); H2 and H3 separate primarily
inside the baseline-saturated core ($d<1$, shaded).}
\label{fig:locality-logodds}
\end{figure*}

\begin{figure}[tb]
\centering
\includegraphics[width=\columnwidth]{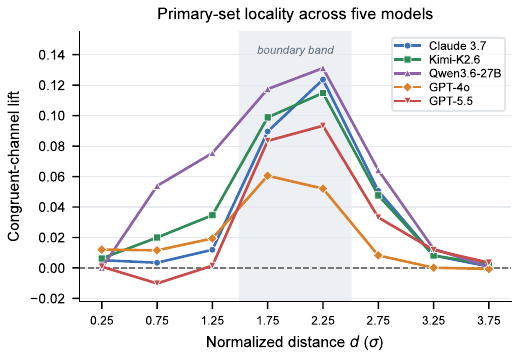}
\caption{Primary-set congruent-channel lift versus normalized distance $d$
across all five models ($8$ chromatic words, $4$ congruent color groups; mean
across color groups per model). Every model peaks within the prespecified
$d=1.5$--$2.5$ boundary band and decays near zero by $d=3.75$ (peak values and
far-field lifts in Table~\ref{tab:five-model-rating}).}
\label{fig:five-model-locality}
\end{figure}

\phantomsection\label{app:logodds}
\noindent\textbf{Locality profile and congruent-channel log-odds.} On the
$62$-word expansion set (Claude, Kimi, Qwen), the congruent lift was humped and
boundary-peaked in every model: $22/24$ model$\times$group curves peaked in
$d\approx1.75$--$2.25$, and the grand-mean profile peaked at $d=1.75$
($+0.088$, between-model SD $\le0.026$). Near-field congruent share reached
$0.77$--$0.90$ and decayed toward $1/11$ in the far field, where residual
enhancement drifted to a model-specific channel
(\emph{yellow}/\emph{pink}/\emph{purple} for Claude/Kimi/Qwen). On the common
primary set ($8$ chromatic words, $4$ congruent groups), all five evaluated
models exhibited the same boundary-peaked rise-and-fall profile, reaching peak
lifts within $d\in[1.75,2.25]$ ($0.061$--$0.131$) and vanishing by $d=3.75$
($-0.001$ to $+0.003$; Fig.~\ref{fig:five-model-locality} and
Table~\ref{tab:five-model-rating}).

To control for softmax ceiling/floor curvature, we analyzed the congruent
channel's log-odds shift:
\[
\begin{aligned}
\Delta L(d)=\frac{1}{|g|}\sum_{w\in g}\Bigl(
&\operatorname{logit}\mathbb{E}[P(c\mid w)]\\
&-\operatorname{logit}\mathbb{E}[P(c\mid\mathrm{neutral})]\Bigr),
\end{aligned}
\]
with $N_{\mathrm{MC}}=500$ joint-Dirichlet draws and probabilities clipped to
$[10^{-6},1-10^{-6}]$ (Fig.~\ref{fig:locality-logodds}A).

\noindent\textbf{A generative link to the integration weight.} We read
$\Delta L$ through a minimal gated cue-integration model
\citep{kordingCausalInferenceMultisensory2007}. In a cell, let
$q_0=\mathbb{E}[P(c\mid\mathrm{neutral})]$ be the visual-only baseline
probability of the congruent channel, and suppose the word, when fully
integrated, adds a fixed semantic log-odds increment $\beta>0$ to that channel,
so that $q_1=\sigma(\operatorname{logit}q_0+\beta)$. An integration weight
$\omega\in[0,1]$, the common-cause posterior of the cue combination, sets how
much of the word is admitted, giving the model-averaged response probability
and its log-odds shift
\begin{align*}
P_1&=(1-\omega)\,q_0+\omega\,q_1=q_0+\omega\,(q_1-q_0),\\
\Delta L&=\operatorname{logit}P_1-\operatorname{logit}q_0 .
\end{align*}
$\Delta L$ increases monotonically in the weight,
$\partial\Delta L/\partial\omega=(q_1-q_0)/[P_1(1-P_1)]>0$, and telescopes at
the two anchors: $\omega{=}0$ gives $\Delta L{=}0$, and $\omega{=}1$ gives
$\Delta L=\operatorname{logit}q_1-\operatorname{logit}q_0=\beta$. Thus
$\Delta L$ is a monotone read-out of the integration weight on $[0,\beta]$, but
a baseline-distorted one, since the same $\omega$ maps to a smaller $\Delta L$
where $q_0$ is nearer one.

\noindent\textbf{Ruling out a distance-invariant weight.} A distance-invariant
semantic influence is constant on the log-odds scale: with the word fully
integrated ($\omega\equiv1$) the shift equals $\beta$ at every distance, and
any weaker but still distance-invariant weight ($\omega(d)\equiv\omega_0$, the
fixed-fusion account) yields a $\Delta L$ that likewise does not decrease with
distance---it is no smaller in the far field, where the baseline $q_0$ is
lower, than in the saturated core (Fig.~\ref{fig:locality-logodds}B, H1). The
data showed the opposite trend: $\Delta L$ was large and positive in the near
field ($d\lesssim2$) in all three models and then changed with distance rather
than holding constant---Claude and Qwen fell through zero, while Kimi rose and
then plateaued above it. The semantic weight is thus distance-dependent rather
than fixed, excluding a constant additive logit bias. Because the far field
($d\gtrsim2$) has baseline $q_0\to0$ and fewer cells per bin, $\Delta L$
carries wide confidence intervals there; the Claude and Qwen point means dip
below zero, but their intervals straddle $\Delta L=0$
(Fig.~\ref{fig:locality-logodds}A), so the distance-dependence conclusion rests
on the precisely estimated near-to-mid field.

\noindent\textbf{The shape of $\Delta L(d)$ alone does not separate the
remaining accounts.} Two distance-dependent weights remain consistent with
$\Delta L(d)$: an uncertainty-weighted account (H2, boundary-peaked
$\omega(d)$) and a consistency-gated account (H3, core-max monotonically
decreasing $\omega(d)$; Fig.~\ref{fig:locality-logodds}B). Near the saturated
core ($q_0\to1$), logit compression caps $\Delta L$ at
$-\ln[(1-\omega)+\omega e^{-\beta}]$, well below $\beta$ unless $\omega\to1$,
so even a monotonically decreasing consistency weight has its near-core lift
suppressed. The two accounts therefore differ chiefly inside the saturated core
($d<1$), precisely where inverting for the weight,
\[
\hat\omega(d)=\frac{\sigma(\operatorname{logit}\hat q_0+\Delta L)-\hat q_0}
{\sigma(\operatorname{logit}\hat q_0+\beta)-\hat q_0},
\]
is ill-conditioned because the denominator $q_1-q_0\to0$ as $q_0\to1$. We
therefore complement $\Delta L(d)$ with two targeted controls below.

\begin{table*}[t]
\centering
\small
\setlength{\tabcolsep}{4pt}
\begin{tabular}{@{}lccccc@{}}
\toprule
Model & Zero-entropy chips & Zero-entropy lift & $\beta_C$ (given $Q$) &
$\Delta R^2$ ($C$ beyond $Q$) & $\Delta R^2$ ($U{\times}C$ beyond $Q{+}C$) \\
\midrule
Claude 3.7 Sonnet & 283/320 & .0176 [.0124, .0233] & +.130 [.016, .246] & .0043 [.0001, .0150] & .0068 [.0001, .0233] \\
Kimi-K2.6         & 262/320 & .0090 [.0059, .0125] & +.306 [.172, .442] & .0246 [.0078, .0514] & .0362 [.0070, .0952] \\
Qwen3.6-27B       & 255/320 & .0156 [.0118, .0195] & +.500 [.421, .582] & .0736 [.0519, .0995] & .0509 [.0199, .0950] \\
\bottomrule
\end{tabular}
\caption{Word-free pure-color baseline (\texttt{qtrbase}) uncertainty control
across three models ($2{,}560$ semantic word$\times$chip cells per model).
Zero-entropy columns report chips with $U=0$ bits on bare patches and their
mean Beta target lift. Within-chip regression columns absorb WCS-chip and
semantic-word fixed effects (removing chip-level $U$ to $<10^{-15}$); all
intervals are $95\%$ CIs from $5{,}000$ chip-clustered bootstraps.}
\label{tab:within-chip}
\end{table*}

\begin{figure*}[tp]
\centering
\includegraphics[width=0.86\textwidth]{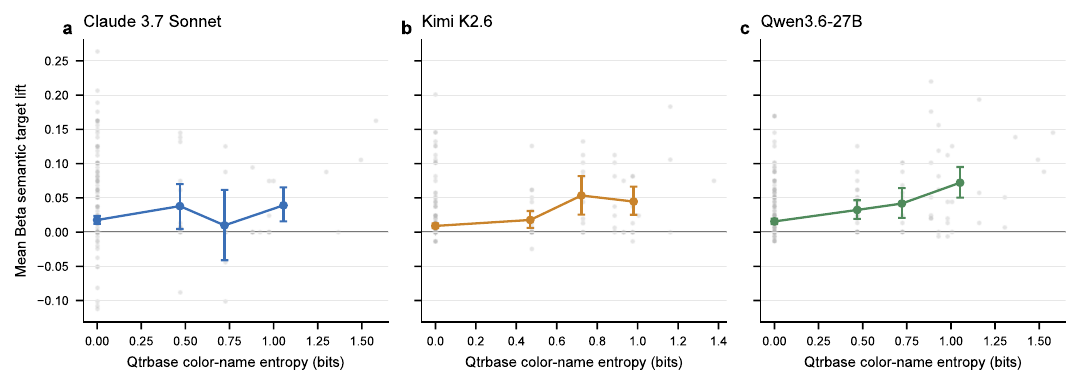}
\caption{Mean Beta semantic target lift plotted against word-free pure-color
(\texttt{qtrbase}) naming entropy $U$ (bits) across (a)~Claude~3.7~Sonnet,
(b)~Kimi-K2.6, and (c)~Qwen3.6-27B. Strictly positive lifts persist even at
$U=0$ bits (unanimously named bare color chips). Error bars show $95\%$
chip-clustered bootstrap intervals.}
\label{fig:uncertainty-curve}
\end{figure*}

\begin{figure*}[tp]
\centering
\includegraphics[width=0.84\textwidth]{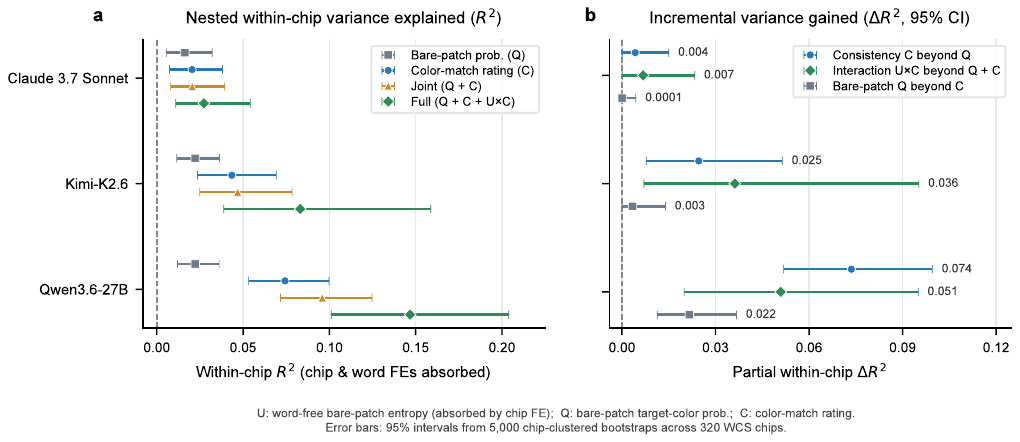}
\caption{Within-chip fixed-effects regression absorbing WCS-chip and
semantic-word indicators ($5{,}000$ chip-clustered bootstraps; chip-level
bare-patch entropy $U$ is absorbed to $<10^{-15}$). (a)~Total within-chip
variance explained ($R^2$) across four nested predictor sets: bare-patch
target-color probability $Q$, color-match consistency rating $C$, joint $Q+C$,
and full $Q+C+U\times C$. (b)~Incremental partial $\Delta R^2$ for consistency
$C$ beyond $Q$, interaction $U\times C$ beyond $Q+C$, and the reverse check
($Q$ beyond $C$); both $C$ and $U\times C$ exceed zero in all three models.}
\label{fig:within-chip}
\end{figure*}

\phantomsection\label{app:qtrbase}
\noindent\textbf{Controlling for word-free color-name uncertainty
(\texttt{qtrbase}).} To test whether semantic lift is merely a function of
baseline color-name ambiguity regardless of semantic--visual match, we paired
each primary-set semantic cell ($8$ words $\times$ $320$ chips $=2{,}560$
cells/model in Claude~3.7~Sonnet, Kimi-K2.6, and Qwen3.6-27B) with three
predictors: chip-level color-name Shannon entropy $U$ (bits) measured on the
word-free $29\times29$-px \texttt{qtrbase} patches, target-specific word-free
probability $Q$, and normalized color-match consistency rating $C$. Two
findings rule out a pure color-name uncertainty account. First, strictly
positive semantic lifts persisted even on zero-entropy \texttt{qtrbase} chips
(where the model named the bare color patch identically across all $10$ draws):
Claude $283/320$ chips, mean lift $+0.0176$ ($95\%$ chip-bootstrap CI
$[0.0124, 0.0233]$); Kimi $262/320$ chips, $+0.0090$ $[0.0059, 0.0125]$; Qwen
$255/320$ chips, $+0.0156$ $[0.0118, 0.0195]$
(Fig.~\ref{fig:uncertainty-curve}). Second, absorbing both WCS-chip and
semantic-word fixed effects---which absorbs chip-level entropy $U$ to machine precision
($<10^{-15}$)---semantic--visual consistency $C$ explained substantial
within-chip variance beyond target-specific $Q$ in every model (partial
$\Delta R^2=0.0043$, $0.0246$, and $0.0736$ for Claude, Kimi, and Qwen;
standardized coefficients $+0.130$, $+0.306$, $+0.500$), and including the
$U\times C$ interaction yielded further $\Delta R^2=0.0068$, $0.0362$, and
$0.0509$, raising total within-chip $R^2$ from $0.016$--$0.022$ ($Q$ alone) to
$0.027$--$0.147$ ($Q+C+U\times C$; all $5{,}000$-draw chip-clustered bootstrap
$95\%$ CIs $>0$; Table~\ref{tab:within-chip} and Fig.~\ref{fig:within-chip}).
Conditional on these three fixed models, semantic--visual consistency therefore
contributes explanatory power beyond baseline naming uncertainty, although
behavioral regression alone does not uniquely identify an internal causal
mechanism.

\begin{figure*}[t]
\centering
\includegraphics[width=0.80\textwidth]{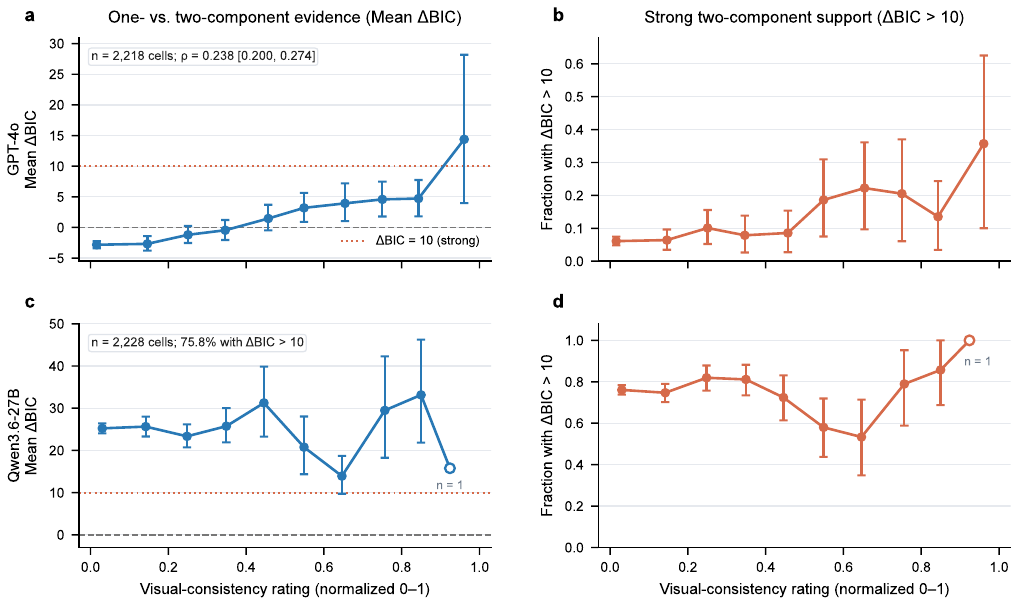}
\caption{Trial-level semantic-versus-visual log-odds mixture diagnostics on
fixed incongruent primary-set word--chip cells for GPT-4o (a, b; $n=2{,}218$
cells) and Qwen3.6-27B (c, d; $n=2{,}228$ cells). Left column: mean
$\Delta\mathrm{BIC}=\mathrm{BIC}_1-\mathrm{BIC}_2$ across ten equal-width
visual-consistency bins (dashed line: $0$; dotted line: $\Delta\mathrm{BIC}=10$).
Right column: fraction of cells with strong two-component support
($\Delta\mathrm{BIC}>10$). Error bars show $95\%$ chip-clustered bootstrap
intervals ($5{,}000$ draws); open markers indicate the single-cell top bin in
Qwen3.6-27B ($n=1$).}
\label{fig:logprob-mixture}
\end{figure*}

\noindent\textbf{Trial-level log-probability mixture diagnostics (GPT-4o and
Qwen3.6-27B).} Under a single fixed additive logit bias, repeated stochastic
trials for a fixed incongruent stimulus should fluctuate around one unimodal
semantic-versus-visual log-odds center, whereas hierarchical within-input
organization permits multi-component trial distributions. For every incongruent
primary-set word--chip cell (where the word's associated color differs from the
chip's full neutral-baseline argmax color; $n=2{,}218$ valid cells in GPT-4o,
$n=2{,}228$ in Qwen3.6-27B; $10$ repetitions per cell), we mapped each trial's
top-$20$ token log-probabilities onto the eleven-BCT simplex and computed the
trial-level semantic-versus-visual log-odds
$\ell_t=\log(p_{t,\mathrm{sem}}/p_{t,\mathrm{vis}})$. Within each cell (with
$\ge6$ valid trials and $\mathrm{SD}(\ell)>10^{-8}$), we fit one-component and
two-component Gaussian mixtures (\texttt{GaussianMixture}, full covariance,
$\mathrm{reg\_covar}=10^{-6}$, $10$ random restarts) and evaluated
$\Delta\mathrm{BIC}=\mathrm{BIC}_1-\mathrm{BIC}_2$ (positive values favor two
components; $\Delta\mathrm{BIC}>10$ indicates strong two-component support).

Both tested models showed clear multi-component structure across incongruent
cells, with distinct profiles across consistency bins
(Fig.~\ref{fig:logprob-mixture}). In GPT-4o, $659/2{,}218$ ($29.7\%$) cells
favored two components ($\Delta\mathrm{BIC}>0$) and $168$ ($7.6\%$) exceeded
$\Delta\mathrm{BIC}>10$, with $\Delta\mathrm{BIC}$ increasing reliably with
visual-consistency rating (overall Spearman $\rho=0.238$, $5{,}000$-draw
chip-bootstrap $95\%$ CI $[0.200, 0.274]$; positive within $7$ of $8$ words,
from \emph{tomato} $-0.07$ to \emph{blue} $+0.52$; bin means rising from
$-2.82$ to $+14.38$). In Qwen3.6-27B, two-component support was pervasive
across the entire consistency range: $2{,}149/2{,}228$ ($96.5\%$) cells favored
two components and $1{,}689$ ($75.8\%$) exceeded $\Delta\mathrm{BIC}>10$, with
bin means spanning $13.9$--$33.2$ and remaining high across all eight words
(per-word strong-support fraction $67.3\%$--$86.4\%$; overall $\rho=-0.054$
$[-0.093, -0.013]$). We emphasize the interpretive boundary of this diagnostic:
ten repetitions per cell and clipped extreme log-probabilities limit mixture
recovery, so positive $\Delta\mathrm{BIC}$ disfavors a single fixed logit
shift without proving latent discrete Bayesian state switching.

\begin{table*}[t]
\centering
\small
\setlength{\tabcolsep}{3.8pt}
\begin{tabular}{@{}lcccccc@{}}
\toprule
Model & Mean word $\rho$ & Fisher $95\%$ CI & Primary peak lift ($d$) & Far lift &
JSD vertex ($\Delta R^2$) & Lift vertex ($\Delta R^2$) \\
\midrule
Claude 3.7 Sonnet & -.768 & [-.887, -.663] & .124 (2.25) & +.0009 & 40.9 (.029) & 59.4 (.010) \\
Kimi-K2.6         & -.758 & [-.847, -.674] & .115 (2.25) & +.0023 & 38.7 (.041) & 52.0 (.061) \\
Qwen3.6-27B       & -.834 & [-.925, -.750] & .131 (2.25) & +.0008 & 39.0 (.064) & 49.4 (.065) \\
GPT-4o            & -.753 & [-.896, -.620] & .061 (1.75) & -.0006 & 46.5 (.012) & 122.0$^{\ast}$ (.001) \\
GPT-5.5           & -.891 & [-.945, -.845] & .093 (2.25) & +.0035 & 43.4 (.004) & 70.2 (.010) \\
\bottomrule
\end{tabular}
\caption{Five-model primary-set color-match rating validation and locality
summary ($8$ chromatic words, $4$ congruent color groups). All $8/8$ words
exhibit negative rating--distance Spearman $\rho$ in every model (Wilcoxon
$p=0.0078$); every model peaks inside $d\in[1.75,2.25]$ and decays near zero at
$d=3.75$. All five JSD quadratic fits are concave with in-range vertices and
outperform linear fits ($\Delta R^2 = R^2_{\text{quad}} - R^2_{\text{lin}} > 0$).
$^{\ast}$GPT-4o's fitted lift vertex falls outside $[0,100]$.}
\label{tab:five-model-rating}
\end{table*}

\section{Independent Color-Match Rating}
\label{sec:rating}

The color-match rating validates the naming-derived distance axis $d$ across
all five primary models ($8$ chromatic words, $4$ congruent color groups) using
an elicitation that requires no verbal color terms.

\begin{figure*}[tp]
\centering
\includegraphics[width=0.85\textwidth]{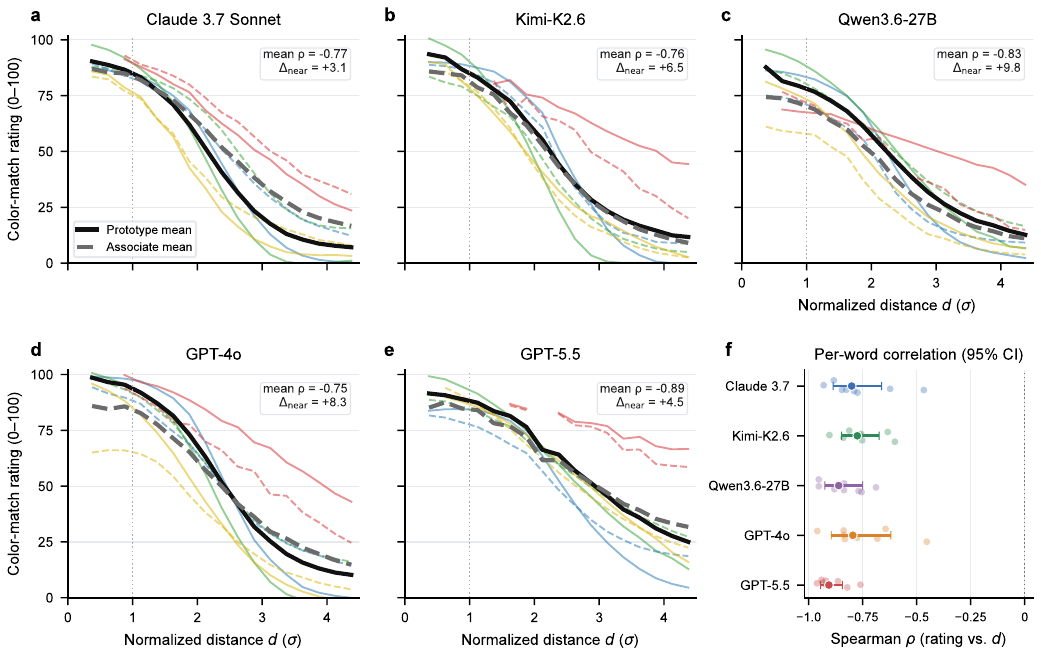}
\caption{Independent color-match rating recovers the naming-derived distance
axis across all five models. (a--e)~Color-match rating ($0$--$100$) binned by
normalized distance $d$ for each model (thin colored lines: individual primary
words, solid prototype and dashed associate; thick lines: word-type means;
dotted vertical line: $d=1$; annotations: mean per-word Spearman $\rho$ and
near-band prototype--associate gap $\Delta_{\mathrm{near}}$). (f)~Summary of
per-word rating--distance Spearman $\rho$ across all five models (faint dots:
eight individual words; filled circles and bars: Fisher-transformed mean and
$95\%$ CI).}
\label{fig:rating}
\end{figure*}

\noindent\textbf{Rating tracks naming-derived distance across all five models.}
In every model, ratings declined strongly and monotonically with $d$
(Table~\ref{tab:five-model-rating} and Fig.~\ref{fig:rating}): mean per-word
Spearman $\rho$ was $-0.768$ (Claude~3.7~Sonnet), $-0.758$ (Kimi-K2.6),
$-0.834$ (Qwen3.6-27B), $-0.753$ (GPT-4o), and $-0.891$ (GPT-5.5), with all
$8/8$ individual words strictly negative in every model (exact two-sided
Wilcoxon $p=0.0078$ per model; Fisher $95\%$ CIs in
Table~\ref{tab:five-model-rating} and Fig.~\ref{fig:rating}f). Because the
separately elicited rating and the naming-derived distance agree across all
five models, $d$ indexes conceptual color proximity rather than an artifact of
the naming baseline.

\begin{figure*}[tp]
\centering
\includegraphics[width=0.85\textwidth]{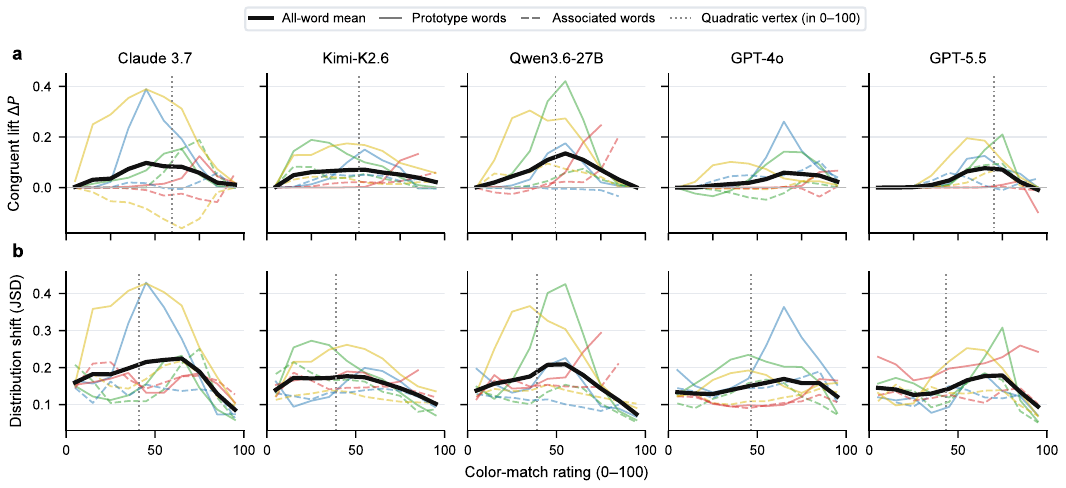}
\caption{Effect magnitude as a function of independent color-match rating
across all five models. (a)~Congruent lift $\Delta P$ and (b)~full-distribution
Jensen--Shannon distance binned by rating (thin colored lines: individual
words, solid prototype and dashed associate; thick black line: all-word mean;
dotted vertical line: quadratic-fit vertex whenever within $[0,100]$). All five
models exhibit concave JSD curves peaking at intermediate ratings
($38.7$--$46.5$; Table~\ref{tab:five-model-rating}).}
\label{fig:rating-invertedu}
\end{figure*}

\noindent\textbf{Inverted-U profile in effect magnitude.} Binned by the
color-match rating, both full-distribution shift (Jensen--Shannon distance) and
congruent lift exhibited an inverted-U profile, weakest in the saturated
prototype core (high rating) and for distant mismatches (low rating) and
strongest at intermediate matches (Table~\ref{tab:five-model-rating} and
Fig.~\ref{fig:rating-invertedu}). For full-distribution JSD, all five models
showed concave quadratic fits with in-range vertices ($38.7$--$46.5$) that
outperformed linear fits ($R^2_{\text{quad}}>R^2_{\text{lin}}$). For
rating-binned congruent lift, quadratic fits likewise outperformed linear fits
in every model, with in-range concave vertices in Claude~3.7~Sonnet ($59.4$),
Kimi-K2.6 ($52.0$), Qwen3.6-27B ($49.4$), and GPT-5.5 ($70.2$), whereas
GPT-4o's empirical binned lift peaked near rating $65$ with a shallow
quadratic curvature placing its fitted vertex outside $[0,100]$ ($122.0$,
$\Delta R^2=0.001$). Because the independent rating tracks the neutral naming
baseline across all five models (Pearson $r=0.53$--$0.64$), controlling for the
baseline leaves small partial correlations ($-0.11$ to $+0.18$), confirming
that the rating re-expresses the same boundary-peaked geometry on an
independent axis. Broad-vocabulary ($62$-word) locality remains evaluated on
Claude~3.7~Sonnet, Kimi-K2.6, and Qwen3.6-27B.

\begin{table*}[t]
\centering
\small
\setlength{\tabcolsep}{4.2pt}
\begin{tabular}{@{}lccccc@{}}
\toprule
Model (chip scope) & Cellwise $r$ [95\% CI] & No-reasoning lift (pp) &
Reasoning lift (pp) & Paired diff.\ $r - nr$ (pp) & Aware rate \\
\midrule
Claude 3.7 (320 chips) & .968 [.962, .974] & +1.94 [+1.41, +2.51] & +2.41 [+1.80, +3.06] & +0.46 [+0.11, +0.85] & .929 \\
Claude 3.7 (40 chips)  & .973 [.954, .989] & +1.86 [+0.58, +3.44] & +2.53 [+0.87, +4.64] & +0.67 [-0.08, +1.58] & .939 \\
Kimi-K2.6 (40 chips)   & .981 [.965, .993] & +0.84 [+0.16, +1.75] & +1.06 [+0.22, +2.11] & +0.22 [-0.42, +1.05] & .788 \\
Qwen3.6-27B (40 chips) & .966 [.937, .987] & +1.58 [+0.69, +2.64] & +1.92 [+0.89, +3.13] & +0.34 [-0.23, +1.00] & .794 \\
\bottomrule
\end{tabular}
\caption{Paired reasoning versus no-reasoning evaluation across three models
(all $8$ primary chromatic words; lifts in percentage points, pp). Cellwise $r$
correlates all $12\text{ words}\times\text{chips}\times 11\text{ BCTs}$
probabilities; intervals are central $95\%$ bounds from $10{,}000$ paired chip
bootstraps. Aware rate gives the lexical interference-awareness fraction across
reasoning traces ($n=38{,}399$ on Claude's full array; $n=4{,}800$ per model on
the $40$-chip subset).}
\label{tab:reasoning-three-models}
\end{table*}

\section{Multi-Model Reasoning Evaluation and Trace Analysis}
\label{sec:reasoning}

We evaluated paired reasoning and no-reasoning runs across three
reasoning-capable models: Claude~3.7~Sonnet across the full $320$-chip primary
array ($38{,}400$ trials/mode) and across a fixed hue- and
lightness-stratified $40$-chip subset (\path{munsell_hue_lightness_40_v1}:
$40$ chips $\times$ $12$ words $\times$ $10$ repetitions $=4{,}800$
trials/mode), alongside Kimi-K2.6 and Qwen3.6-27B on the identical $40$-chip
subset.

\begin{figure*}[t]
\centering
\includegraphics[width=0.84\textwidth]{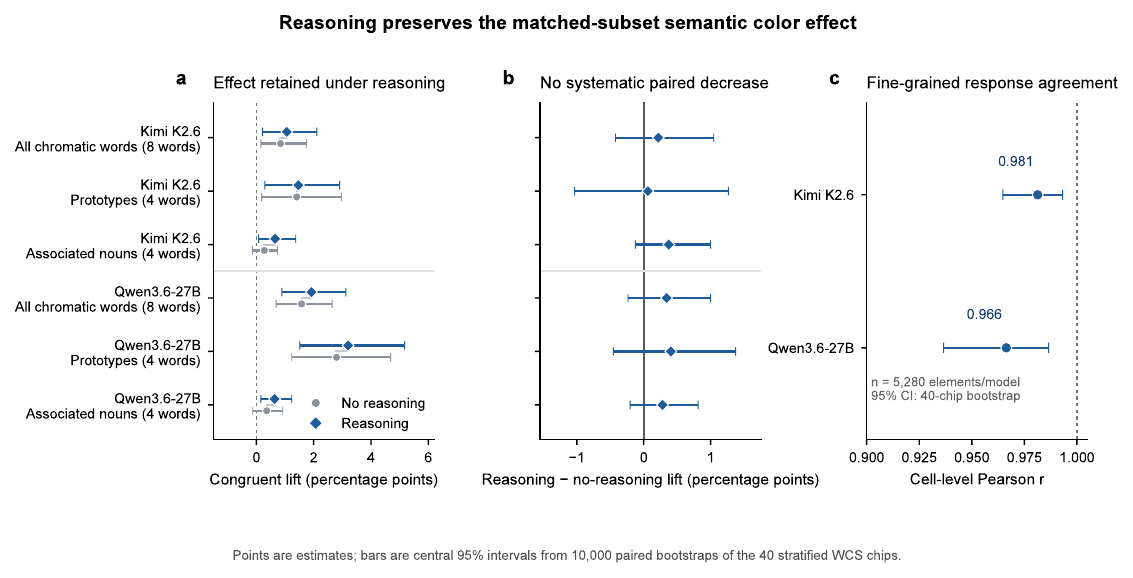}
\caption{Matched $40$-chip paired reasoning evaluation on Kimi-K2.6 and
Qwen3.6-27B ($10{,}000$ paired chip bootstraps). (a)~Congruent lift (pp) with
and without explicit reasoning across all eight chromatic words, prototypes,
and associates. (b)~Paired reasoning-minus-no-reasoning differences show no
attenuation. (c)~Cellwise response-probability agreement ($n=5{,}280$ elements
per model).}
\label{fig:reasoning-cellwise}
\end{figure*}

\noindent\textbf{Behavioral persistence across three models.} On the matched
$40$-chip subset (Table~\ref{tab:reasoning-three-models} and
Fig.~\ref{fig:reasoning-cellwise}), cell-level eleven-BCT response
probabilities ($5{,}280$ elements/model) aligned tightly between reasoning and
no-reasoning modes in every model: Pearson $r=0.973$ $[0.954, 0.989]$ for
Claude, $0.981$ $[0.965, 0.993]$ for Kimi-K2.6, and $0.966$ $[0.937, 0.987]$
for Qwen3.6-27B ($10{,}000$ paired chip bootstraps; mean cellwise JS distances
$0.068$ and $0.094$ for Kimi and Qwen, below their within-no-reasoning
split-half floors of $0.132$ and $0.129$). Congruent lifts across the eight
chromatic words remained strictly positive under explicit reasoning in all
three models (Claude $+2.53$ $[+0.87, +4.64]$~pp, Kimi $+1.06$
$[+0.22, +2.11]$~pp, Qwen $+1.92$ $[+0.89, +3.13]$~pp). Paired
reasoning-minus-no-reasoning differences showed no attenuation under reasoning
in any model: all three $40$-chip $95\%$ intervals straddled zero with slightly
positive point estimates (Claude $+0.67$ $[-0.08, +1.58]$~pp; Kimi $+0.22$
$[-0.42, +1.05]$~pp; Qwen $+0.34$ $[-0.23, +1.00]$~pp; on Claude's full
$320$-chip array, $+0.46$ $[+0.11, +0.85]$~pp).

\begin{figure*}[t]
\centering
\includegraphics[width=0.82\textwidth]{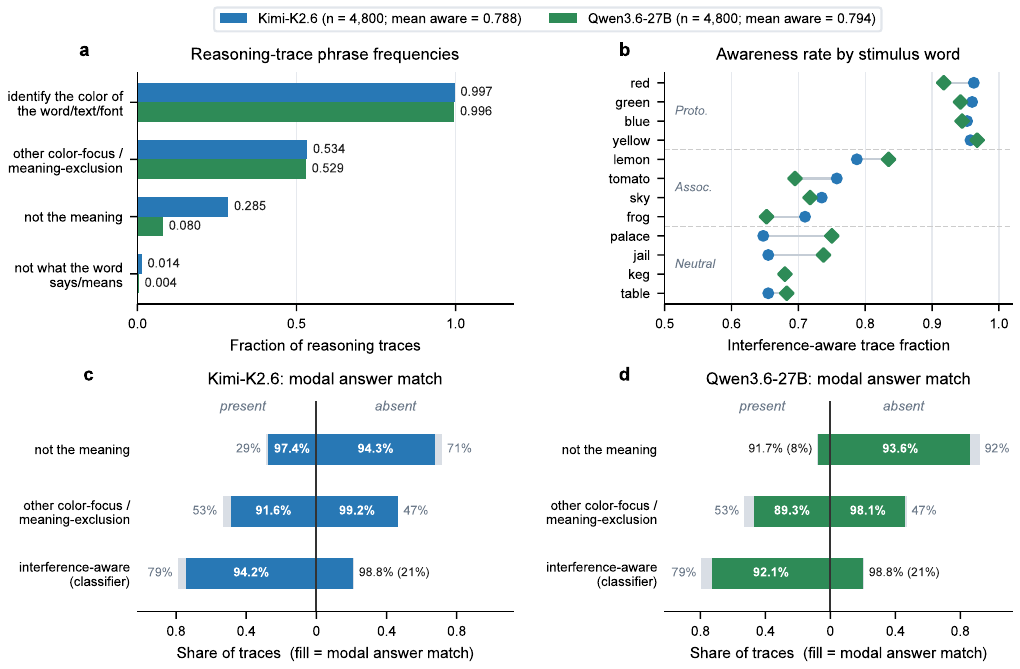}
\caption{Reasoning-trace awareness and trial-level modal answer match in
Kimi-K2.6 and Qwen3.6-27B ($n=4{,}800$ traces per model across the $40$-chip
primary subset), matching the analysis of Claude~3.7~Sonnet in main text
Fig.~\ref{fig:involuntary}B--C. (a)~Trace frequencies of the four color-focus and meaning-exclusion
phrase categories. (b)~Interference-aware fraction per primary word, highest
($92\%$--$96\%$) on color prototypes. (c,~d)~Diverging modal answer-match bars
comparing traces where each exclusion phrase or awareness label is present
(left) vs.\ absent (right); bar length gives trace share and colored fill gives
modal answer-match rate.}
\label{fig:reasoning-traces}
\end{figure*}

\noindent\textbf{Trace-level awareness and modal answer match in Kimi-K2.6 and
Qwen3.6-27B.} Applying the exact lexical classifier and phrase categories from
main text Fig.~\ref{fig:involuntary}B--C to all $4{,}800$ reasoning traces per model
(Fig.~\ref{fig:reasoning-traces}) revealed closely parallel trace patterns to
Claude. Nearly every trace explicitly framed the task as color identification
(\emph{identify the color of the word/text/font}: Kimi $99.7\%$, Qwen
$99.6\%$), mentioned its final answer color ($100.0\%$ / $99.9\%$), and
concluded on it as the last BCT token ($93.6\%$ / $92.5\%$). Overall lexical
interference awareness was $78.8\%$ in Kimi and $79.4\%$ in Qwen, peaking at
$91.8\%$--$96.3\%$ on color prototype words (\emph{red}, \emph{green},
\emph{blue}, \emph{yellow}), $65.3\%$--$83.5\%$ on associated nouns, and
$64.8\%$--$75.0\%$ on neutral controls (Fig.~\ref{fig:reasoning-traces}b).
Over half of all traces contained explicit color-focus or meaning-exclusion
phrasings (\emph{other color-focus / meaning-exclusion}: Kimi $53.4\%$, Qwen
$52.9\%$; \emph{not the meaning}: $28.5\%$ / $8.0\%$; \emph{not what the word
says/means}: $1.4\%$ / $0.4\%$; Fig.~\ref{fig:reasoning-traces}a).

Mirroring main text Fig.~\ref{fig:involuntary}C, we partitioned all $4{,}800$ traces per model by
presence versus absence of explicit meaning-exclusion phrases and scored how
often each trial matched its cell's modal response
(Fig.~\ref{fig:reasoning-traces}c,d). Even when traces explicitly wrote out
meaning exclusion, roughly $89\%$--$97\%$ of trials still landed on the cell's
dominant answer: for \emph{not the meaning}, modal match was $97.4\%$ present
vs.\ $94.3\%$ absent in Kimi ($91.7\%$ vs.\ $93.6\%$ in Qwen); for \emph{other
color-focus / meaning-exclusion}, $91.6\%$ vs.\ $99.2\%$ in Kimi ($89.3\%$
vs.\ $98.1\%$ in Qwen); and for overall classifier-aware traces, $94.2\%$ vs.\
$98.8\%$ in Kimi ($92.1\%$ vs.\ $98.8\%$ in Qwen). The slightly lower modal
match on exclusion-present trials in the broader category reflects longer,
more cautious traces on inherently ambiguous boundary chips rather than
elimination of the semantic shift, as confirmed by the preserved congruent
lifts above. We note that reasoning persistence is established across these
three tested reasoning models (full $320$ chips on Claude; matched $40$ chips
on Kimi and Qwen) and was not tested on GPT-4o or GPT-5.5.

\FloatBarrier
\section{Use of AI Tools}
\label{sec:ai-tools}

Beyond serving as the experimental subjects under study, AI tools were used to
assist the preparation of this work. They were used to polish the writing and
check spelling and grammar, and to help write and organize the experiment and
analysis code. All experimental design, statistical analyses, and scientific
claims were devised and verified by the authors, who take full responsibility
for the content.

\end{document}